%% file: main.tex
\pdfoutput=1

\documentclass[10pt,twocolumn,letterpaper]{article}

\ifdefined\pdfsuppressptexinfo\pdfsuppressptexinfo=-1\fi

\usepackage[pagenumbers]{cvpr} %

\input{preamble}

\definecolor{cvprblue}{rgb}{0.21,0.49,0.74}
\usepackage[breaklinks,colorlinks,allcolors=cvprblue]{hyperref}
\hypersetup{
    pdftitle={How Far Can We Compress? On the Limits of KV Caching for Vision-and-Language Navigation},
    pdfauthor={Wenhan Jiang, Jiabao Wu, Linrui Xu, Lizheng Zu, Yue Zeng, Yanshan Li, Pan Zhou},
}

\input{dqr_labels}

\title{How Far Can We Compress? On the Limits of KV Caching for
Vision-and-Language Navigation}

\author{%
Wenhan Jiang$^{1*}$ \quad
Jiabao Wu$^{1*}$ \quad
Linrui Xu$^{2}$ \quad
Lizheng Zu$^{1\dagger}$ \\
Yue Zeng$^{3}$ \quad
Yanshan Li$^{1}$ \quad
Pan Zhou$^{4}$ \\[4pt]
$^{1}$Shenzhen University \qquad
$^{2}$Central South University \\
$^{3}$The University of Hong Kong \qquad
$^{4}$Singapore Management University
}

\begin{document}
\maketitle
\begingroup
  \renewcommand{\thefootnote}{\fnsymbol{footnote}}
  \footnotetext[1]{Equal contribution.}
  \footnotetext[2]{Corresponding author.}
\endgroup
\input{sec/0_abstract}

\input{sec/1_introduction}
\input{sec/2_related_work}
\input{sec/3_mechanism}
\input{sec/4_method}
\input{sec/5_experiments}
\input{sec/6_conclusion}
\input{sec/7_llm_usage}
{
    \small
    \bibliographystyle{ieeenat_fullname}
    \bibliography{references}
}
\clearpage
\maketitlesupplementary
\appendix
\raggedbottom
\makeatletter
\setlength{\@fptop}{0pt}
\setlength{\@dblfptop}{0pt}
\makeatother

\input{sec/S0_overview}
\input{sec/A_offline_protocol}
\input{sec/B_offline_results}
\input{sec/C_online_details}

\input{sec/D_ranking_recovery}
\input{sec/E_local_analysis}
\end{document}

%% file: preamble.tex
\usepackage{xcolor}
\usepackage{colortbl}
\usepackage{amsthm}
\usepackage{mathtools}
\usepackage{array}
\usepackage{needspace}
\usepackage{placeins}
\usepackage{stfloats}
\usepackage{enumitem}
\usepackage{tikz}
\usetikzlibrary{arrows.meta,positioning}
\usepackage{algorithm}
\usepackage{algpseudocode}
\usepackage{xspace}

\graphicspath{{figures/}}

\newcounter{pendingcount}

\AtEndDocument{\typeout{PENDING PLACEHOLDERS: \arabic{pendingcount}}}

\newcommand{\Ours}{OpKV\xspace}

\definecolor{TierFour}{HTML}{86B6EF}
\definecolor{TierEight}{HTML}{3987E5}
\definecolor{TierSixteen}{HTML}{184F95}
\definecolor{ArmOurs}{HTML}{2A78D6}
\definecolor{ArmEvict}{HTML}{EB6834}
\definecolor{InkMuted}{HTML}{52514E}

\definecolor{TableGain}{HTML}{176F62}
\definecolor{TableStats}{HTML}{B33432}
\colorlet{TableOurs}{black!6}

\newtheorem{theorem}{Theorem}
\newtheorem{proposition}[theorem]{Proposition}

\theoremstyle{definition}

\theoremstyle{remark}

\newcommand{\E}{\mathbb{E}}

\newcommand{\softmax}{\operatorname{softmax}}

%% file: dqr_labels.tex
\definecolor{DQRD}{HTML}{D47738}
\definecolor{DQRQ}{HTML}{326BCD}
\definecolor{DQRR}{HTML}{009A84}
\definecolor{DQRInk}{HTML}{283444}
\DeclareRobustCommand{\DQRTag}[2]{%
  \tikz[baseline=(word.base)]{%
    \node[fill=DQR#1!18,draw=DQR#1!65!black,line width=.35pt,
      text=black,rounded corners=1.8pt,inner xsep=2pt,inner ysep=1.2pt,
      text height=7.2pt,text depth=2.2pt,
      font=\rmfamily\mdseries\upshape]
      (word) {\hspace{3.4pt}#2};%
    \draw[DQR#1,line width=1.4pt,line cap=round]
      ([xshift=2.7pt,yshift=1.6pt]word.south west) --
      ([xshift=2.7pt,yshift=-1.6pt]word.north west);%
    \path ([yshift=.5pt]word.north west) --
      ([yshift=-.5pt]word.south east);%
  }%
}
\DeclareRobustCommand{\DQRBadge}[1]{\DQRTag{#1}{#1}}
\DeclareRobustCommand{\DQRName}[2]{\DQRTag{#1}{#1\kern.3em#2}}

\DeclareRobustCommand{\DQRTriplet}{%
  \mbox{\DQRBadge{D}\kern.5pt\DQRBadge{Q}\kern.5pt\DQRBadge{R}}}
\DeclareRobustCommand{\DQRSequence}[3]{%
  \mbox{\DQRBadge{#1}\kern.5pt\DQRBadge{#2}\kern.5pt\DQRBadge{#3}}}
\DeclareRobustCommand{\DQRShared}[1]{\mbox{Shared~\DQRBadge{#1}}}
\DeclareRobustCommand{\DQRDirect}{\mbox{Direct~\DQRTriplet}}

%% file: sec/0_abstract.tex
\begin{abstract}
Compressing the visual key-value (KV) cache of vision-and-language
navigation (VLN) agents involves two decisions: which entries to retain
and at what precision to store them. Hybrid methods typically derive
both decisions from a single attention-based importance ranking, which
assumes that entries worth retaining also deserve higher precision.
We find that an entry can be costly to delete yet tolerate
low-precision storage. A local analysis explains this mismatch:
attention measures how strongly an entry is used, but deletion and
quantization alter the entry in different ways.
In controlled offline experiments on NaVILA, NaVid, and StreamVLN,
matching measured rankings to operations lowers reference-action NLL by
2\%--11\% compared with reusing the measured deletion ranking, at the same
operation counts and bytes. Used as an oracle, these rankings lower NLL
by 16\%--38\% compared with the strongest of five adapted scoring rules,
leaving headroom for operation-aware signals.
Building on this finding, we introduce \Ours, a training-free method in
which attention scores guide deletion and an attention-output
reconstruction loss, computed with queries the model has already
produced, guides precision allocation.
Across 18,372 closed-loop episode executions on R2R-CE and RxR-CE,
\Ours retains 95.67\%--101.97\% of the uncompressed agents' navigation
success rate on all three frameworks at a nominal visual-KV compression
of approximately 18$\times$.
These results identify operation-specific signals, beyond a shared
attention ranking, as a complementary axis for KV-cache compression.
\end{abstract}

%% file: sec/1_introduction.tex
\begin{figure}[!t]
\centering
\input{figures/fig1_assumption}%
\caption{\textbf{Important Is Not the Same as Precise.}
\emph{Top:} to follow the instruction, the agent needs the framed
picture's location, not its fine detail.
(a)~Hybrid KV-cache compression typically assigns both retention and
precision from one shared attention-based ranking.
(b)~The two decisions can instead use separate signals: attention
identifies the entries to retain, and an attention-output
reconstruction loss sets their precision.
\emph{Offline allocation reference (bottom):} reduction in mean reference-action NLL relative to
Layer-DefensiveKV on StreamVLN at budget~B1, for five adapted baseline
scores and for \DQRDirect{}, which allocates each
operation by its own measured response, at the same operation counts and bytes as reported in Table~\ref{m:tab:value}.}
\label{m:fig:assumption}
\end{figure}
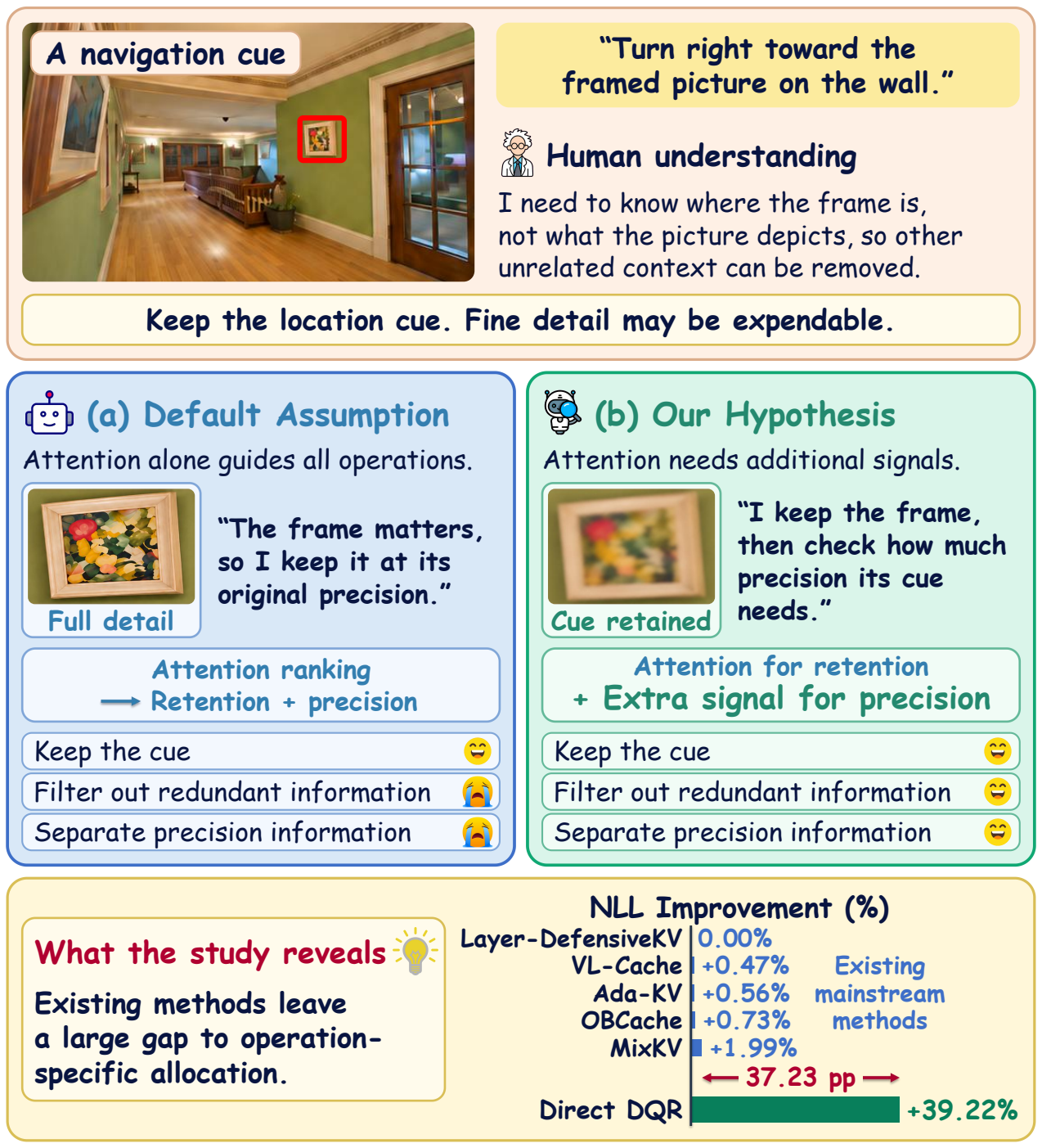

\section{Introduction}
\label{m:sec:intro}
Vision-and-language navigation (VLN) requires an embodied agent to choose
each action from the instruction, the current view, and the accumulated
visual context \cite{anderson2018vln,krantz2020vlnce}. As a trajectory
gets longer, the visual part of a multimodal language model's key-value
(KV) cache can grow linearly with the history
\cite{zhang2024navid,cheng2025navila,wei2025streamvln}. For NaVid on
R2R-CE, one decision reads 287 visual positions on average; their FP16
keys and values occupy 143.7\,MiB across 32 layers, and the largest
single-decision cache exceeds 1.1\,GiB. A practical agent must compress
this cache under a fixed byte budget without losing navigation quality,
which involves two coupled decisions: deletion determines \emph{which}
visual entries survive, and quantization determines \emph{how precisely}
each survivor is stored.

Existing methods make the first of these decisions, deletion, mainly
from attention: they keep frequently or recently attended entries, adapt
budgets across heads, layers, and modalities, or estimate each
deletion's effect on the attention output
\cite{zhang2023h2o,oren2024tova,li2024snapkv,feng2024ada,feng2025taming,
tu2024vlcache,liu2025mixkv,gu2025obcache,goel2025caote,devoto2025expected}.
Precision allocation also matters: under a tight budget, keeping more
entries at lower precision can outperform keeping fewer at full
precision \cite{zhang2025moretokens}. Hybrid methods therefore add
precision tiers, but typically derive both decisions from one importance
ranking \cite{yang2024mikv,zhang2026rdkv,wang2026hqekv}.
The shared ranking illustrated in Figure~\ref{m:fig:assumption}(a) assumes
that the entries most worth retaining also deserve the highest precision.
Does this assumption hold for
navigation caches?

It does not. We discover a mechanism that decouples deletion importance
from quantization importance: \emph{an entry can be costly to delete yet
tolerate low precision}. Matching each
operation to its own ranking improves equal-budget compression on three
state-of-the-art VLN frameworks, NaVILA, NaVid, and StreamVLN.
Attention measures only how strongly a query uses an entry: deletion
removes its entire attention-weighted contribution, whereas quantization
perturbs its key and value through rounding errors, so equal attention
can yield different effects. Offline, we perturb one group of visual
entries at a time and measure deletion damage \DQRBadge{D}, quantization
damage \DQRBadge{Q}, and restoration benefit \DQRBadge{R} in the negative
log-likelihood (NLL) of the model's original action; \DQRBadge{D} is
weakly anticorrelated with \DQRBadge{Q} and \DQRBadge{R}.
At matched operation counts and bytes, allocation by these measured
rankings, which we call \DQRDirect{}, lowers mean NLL by 2\%--11\%
relative to reusing the deletion ranking for every operation, as
Section~\ref{m:sec:value} shows. As an oracle, it lowers NLL by
16\%--38\% relative to the strongest of five adapted scores in
Figure~\ref{m:fig:offline}, headroom that current scores leave unused.
A shared ranking also has a ceiling: under a separable damage model,
Proposition~\ref{m:prop:single-ranking} in
Appendix~\ref{a:sec:single-ranking} shows that it suffices when the
operations' damages are proportional across entries; otherwise the preferred
order can change with the budget, so it can miss the
operation-specific optimum. Closing this gap calls for
operation-specific signals.

This discovery motivates \Ours, a training-free hybrid KV-cache
compression method (Section~\ref{m:sec:mechanism}) that makes the
separate decisions of Figure~\ref{m:fig:assumption}(b) with
inference-time signals. As shown in Figure~\ref{m:fig:pipeline}, it
retains the highest-attention visual entries, then assigns each
INT4, INT8, or FP16 precision under the byte budget using an
attention-output reconstruction loss over queries the model has already
produced; text KV stays native. In closed-loop experiments spanning
18,372 episode executions on R2R-CE and RxR-CE, it retains
95.67\%--101.97\% of the uncompressed agents' success rate on all three
frameworks at approximately 18$\times$ nominal visual-KV compression,
with no significant loss of success in any condition; on NaVid, it
stores three times as many visual entries as eviction alone under the
same cap and recovers nearly half of the lost success rate.

Our contributions are:
\begin{itemize}[leftmargin=*,itemsep=1pt,topsep=2pt]
\item We identify an upper bound for KV-cache compression in VLN that
existing methods fall far short of: at matched bytes, an oracle
allocation lowers action NLL by 16\%--38\% relative to the best of five
adapted methods.
\item We trace this gap to the shared attention ranking: deletion and
quantization favor different entries, so rankings matched to each
operation beat every shared ranking in all six model--budget settings.
\item We propose \Ours, a training-free method that retains entries by
attention and sets precision by attention-output reconstruction;
at about 18$\times$ nominal visual-KV compression, it keeps
95.67\%--101.97\% of the native success rate across three frameworks
and two benchmarks.
\end{itemize}

%% file: figures/fig1_assumption.tex
\includegraphics[width=\linewidth]{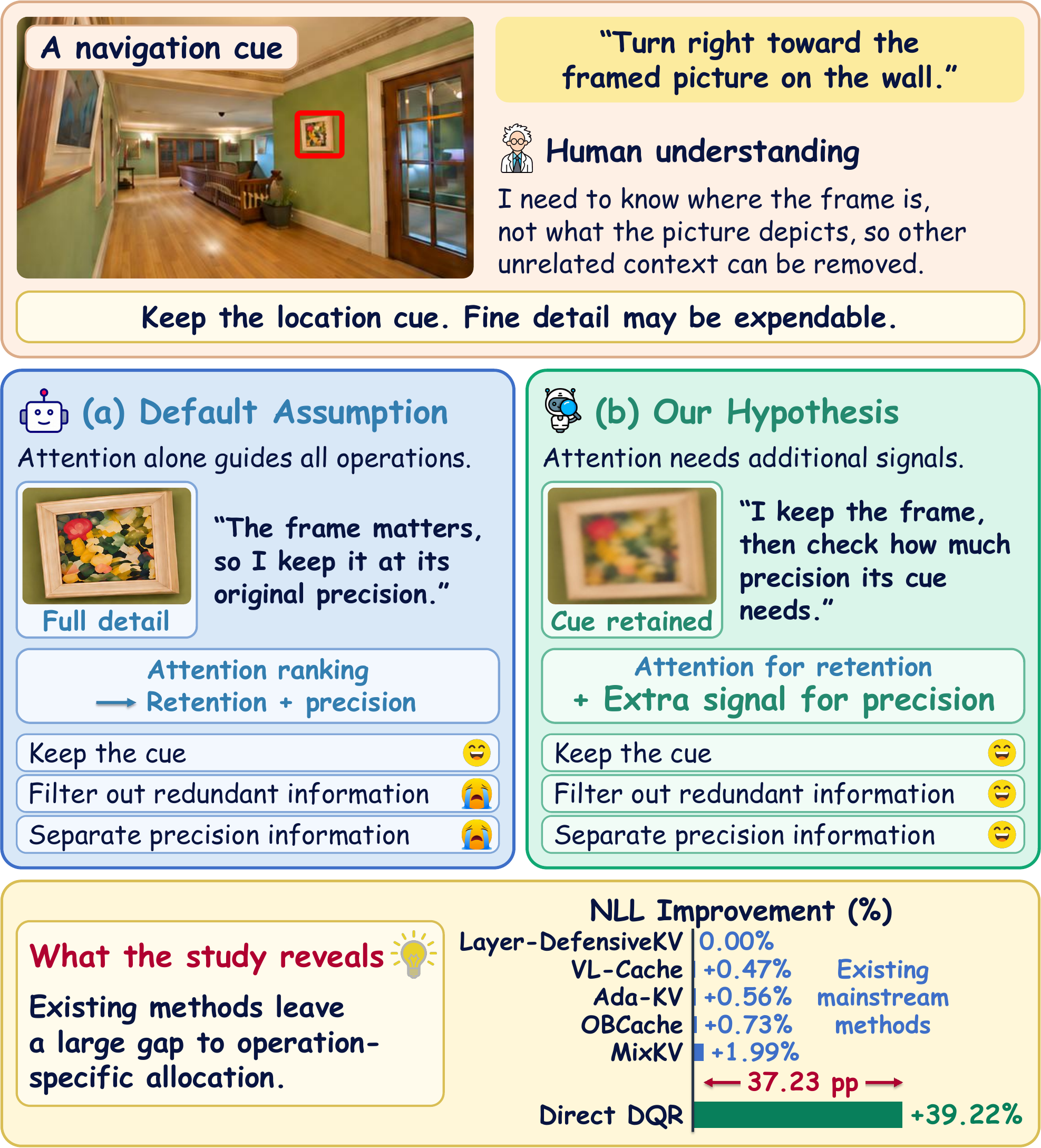}%

%% file: sec/2_related_work.tex
\section{Related Work}
\label{m:sec:related}

\noindent\textbf{Attention-Based Eviction and Quantization.}\quad
H2O, SnapKV, and TOVA select cache entries using accumulated attention,
a prompt observation window, and the current query, respectively
\cite{zhang2023h2o,li2024snapkv,oren2024tova}, while StreamingLLM keeps
the initial attention-sink tokens and a recent window
\cite{xiao2023streamingllm}. PyramidKV, Ada-KV, and DefensiveKV
refine how these scores are budgeted and aggregated across heads and
layers \cite{cai2024pyramidkv,feng2024ada,feng2025taming}; VL-Cache and MixKV adapt
selection to vision-language models through sparsity- and modality-aware
budgets and importance--diversity mixing
\cite{tu2024vlcache,liu2025mixkv}. Quantization reduces the
storage cost of retained entries: KIVI and KVQuant quantize keys per
channel and values per token \cite{liu2024kivi,hooper2024kvquant},
while MiKV and ZipCache use
importance or attention saliency to assign precision
\cite{yang2024mikv,he2024zipcache}. Keeping more tokens at lower
precision can outperform keeping fewer at full precision
\cite{zhang2025moretokens}, and hybrid methods further combine
deletion and precision tiers through importance weights or thresholds
\cite{zhang2024qhitter,zhang2026rdkv,wang2026hqekv}. Our focus is whether a shared
importance ranking provides enough information for both decisions.

\noindent\textbf{Estimating Compression Error.}\quad
VATP weights attention by value norms \cite{guo2024vatp}, CAOTE and
OBCache use output-related criteria for eviction
\cite{goel2025caote,gu2025obcache}, and Expected Attention estimates
each entry's contribution to the attention output of future queries
\cite{devoto2025expected}. AATC allocates bits to minimize
attention-aware distortion \cite{laus2026aatc}. VECTOR uses separate
signals for retention, approximation, and eviction \cite{lin2026vector}.
In weight quantization, AdaRound and GPTQ minimize layer-output
reconstruction error, and HAWQ assigns bit widths by Hessian-based
sensitivity \cite{nagel2020adaround,frantar2023gptq,dong2019hawq}.
Our study quantifies the allocation cost of reusing deletion importance
for precision decisions in VLN caches. \Ours uses already-computed
queries to turn this finding into attention-based retention and
reconstruction-guided precision allocation.

\noindent\textbf{Vision-and-Language Navigation.}\quad
Earlier VLN agents encode the navigation history with history
transformers or topological maps \cite{chen2021hamt,an2025etpnav}.
NaVid represents past and current frames at different resolutions
\cite{zhang2024navid}; NaVILA samples a bounded frame history and
predicts language-based movement commands \cite{cheng2025navila};
StreamVLN combines a recent dialogue window with a slowly updated visual
memory and reuses KV across turns \cite{wei2025streamvln}. These
frameworks require different cache interfaces, motivating our VLN
adaptations. Existing efficiency methods prune or merge visual tokens,
select history frames, or reuse computation across observations
\cite{zhang2025uninavid,lu2026stepnav,zheng2025efficientvln,zheng2026vlncache,zheng2026freqcache}.
\Ours complements these approaches by allocating stored visual-KV bytes
between retained entries and their precision.

%% file: sec/3_mechanism.tex
\section{Analysis and Method}
\label{m:sec:mechanism}
\begin{figure}[t]
\centering
\includegraphics[width=\linewidth]{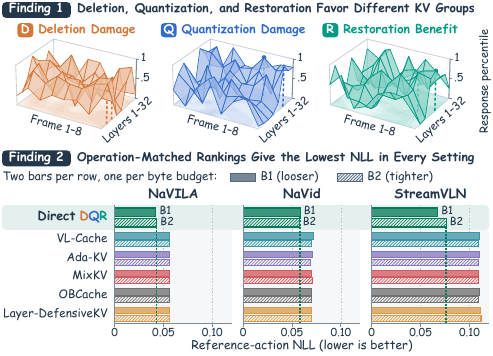}
\caption{\textbf{Separate Rankings Improve Allocation at the Same Budget.}
Finding~1: deletion, quantization, and restoration favor different KV
groups. The top row shows the response percentiles of deletion damage
\DQRBadge{D}, quantization damage \DQRBadge{Q}, and restoration benefit
\DQRBadge{R} over the 64 KV groups of an illustrative NaVILA state,
where each group is one frame in a four-layer block.
Finding~2: operation-matched rankings give the lowest NLL in every
setting. The bottom row shows the mean reference-action NLL of
\DQRDirect{} and five adapted scores on three frameworks, with solid bars
for the looser budget B1 and hatched bars for the tighter budget B2.
\DQRDirect{}, an oracle using measured responses, also beats every
shared ranking; Table~\ref{a:tab:score-nll} lists all values.}
\label{m:fig:offline}
\end{figure}

An entry's importance for retention does not determine its precision
needs. We explain why attention alone cannot separate the two damages
and define operation-specific responses that measure them;
Figure~\ref{m:fig:offline} previews the offline findings. We then
present \Ours, which makes the two decisions with separate online
signals.

\subsection{Why Attention Alone Is Insufficient}
\label{m:sec:usage-sensitivity}
Attention measures how strongly a query uses an entry. The effect of
changing that entry also depends on what information it contains
\cite{kobayashi2020attention} and how the operation changes it.
For one attention head with weights
$p_i$ and output $o=\sum_i p_i v_i$, deleting position $i$
changes the output by exactly
\begin{equation}
 o_{-i}-o=p_i\frac{o-v_i}{1-p_i}.
 \label{m:eq:delete-local}
\end{equation}
For quantization errors $\delta k_i$ and $\delta v_i$, the first-order
change is
\begin{equation}
 \delta o\approx\sum_i p_i e_i^{\mathrm q},\qquad
 e_i^{\mathrm q}=\delta v_i+
 \frac{q^\top\delta k_i}{\sqrt d}(v_i-o).
 \label{m:eq:per-use}
\end{equation}
Deletion depends on the contrast between $v_i$ and the current output.
Quantization depends on rounding errors in both keys and values:
value errors change the stored content, while key errors change the
attention paid to it. Thus even identical attention weights can produce
different deletion and quantization effects. An entry that can be stored
exactly at low precision may be costly to delete yet need no precision
upgrade, like the framed picture in Figure~\ref{m:fig:assumption}; conversely,
a less attended entry may need high precision if its rounding errors are
large. Appendix~\ref{a:app:counter} gives an explicit example with
opposite deletion and precision rankings under the same attention and
loss.

The common attention factor therefore does not determine which
operation is least damaging. Proposition~\ref{m:prop:single-ranking} in
Appendix~\ref{a:sec:single-ranking} shows that a shared ranking suffices
when separable damages differ across operations only by constant factors;
otherwise, the preferred order can change with the budget.
We next define responses that measure how the rankings differ in
navigation caches.

\begin{figure*}[t]
\centering
\includegraphics[width=\textwidth]{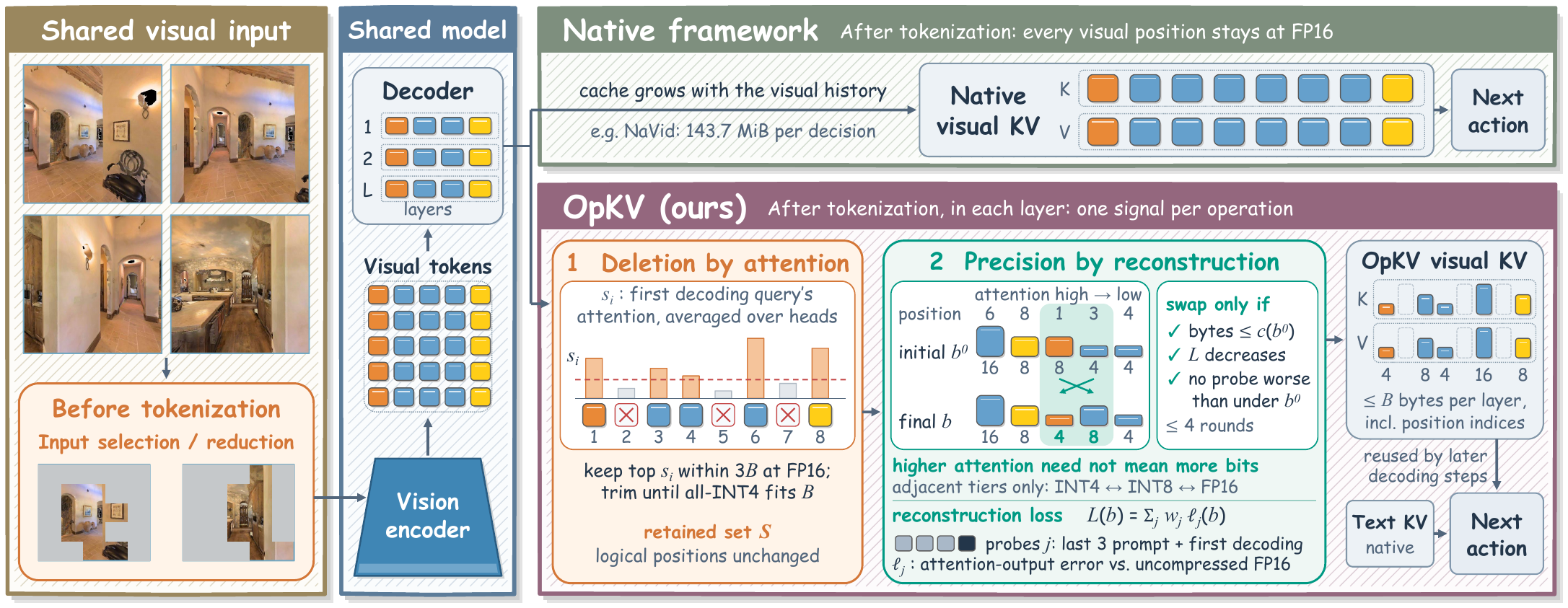}
\caption{\textbf{\Ours Separates Retention from Precision Allocation.}
Both branches share the visual input and each framework's input
selection or reduction. After tokenization, \Ours deletes visual KV by
attention and sets the retained entries' precision by attention-output
reconstruction within budget $B$; text KV stays native. At about
18$\times$ nominal visual-KV compression, \Ours retains 95.67\%--101.97\% of
the native success rate.}
\label{m:fig:pipeline}
\end{figure*}

\subsection{Measuring Operation-Specific Responses}
\label{m:sec:measure}\label{sec:currentlabels}
To isolate the effect of a cache operation, we fix the instruction,
visual history, and prompt of a navigation state $x$ before a decision.
Its reference action $y^*=(y_1^*,\ldots,y_T^*)$ is the
model's own decoded action under a high-precision cache. Under a cache
configuration $C$, we score the reference by teacher-forced
negative log-likelihood (NLL),
\begin{equation}
\mathcal L_x(C)=-\frac{1}{|\mathcal T_x|}
\sum_{t\in\mathcal T_x}\log p_C(y_t^*\mid x,y_{<t}^*),
\label{m:eq:nll}
\end{equation}
where $\mathcal T_x$ excludes the end-of-sequence marker; the navigation
STOP action remains scored. Lower NLL means stronger support for the
same action, even when the decoded action does not change.

We include restoration to identify which already-quantized entries
benefit most from the limited budget for high-precision storage.
We perturb one visual cache group $g$ at a time while protecting text
positions. A group combines visual positions from one temporal view
within a block of layers. Let $C_b$ store all visual groups in the $b$-bit format KC$b$
of a fixed quantizer, which quantizes keys per channel and values per
position. Then
\begin{equation}
\begin{aligned}
D(g)&=\mathcal L_x(C_8^{-g})-\mathcal L_x(C_8),\\
Q(g)&=\mathcal L_x(C_4^{g\downarrow2})-\mathcal L_x(C_4),\\
R(g)&=\mathcal L_x(C_2)-\mathcal L_x(C_2^{g\uparrow8})
\end{aligned}
\label{m:eq:dqr}
\end{equation}
measure the damage of deleting $g$, the damage of lowering it from KC4
to KC2, and the benefit of restoring it from KC2 to KC8. Restoration is
a precision upgrade, so \DQRBadge{Q} and \DQRBadge{R} describe two directions
of precision allocation, not two more operations.
Each response depends on its operation and its background cache. Small
\DQRBadge{D} and \DQRBadge{Q} favor deleting or quantizing $g$; large
\DQRBadge{R} favors protecting it.

We compare two ways of assigning the same storage budget. A shared
ranking guides every operation; \DQRDirect{} uses \DQRBadge{D} to choose
entries for deletion, \DQRBadge{Q} to choose entries for lower precision,
and \DQRBadge{R} to choose entries for high-precision protection. The available operations and
stored bytes are the same.

%% file: sec/4_method.tex
\subsection{Attention-Based Retention in VLN}
\label{m:sec:method}\label{m:sec:keep}
The responses in Eq.~\eqref{m:eq:dqr} need interventions and reference
actions, so \Ours separates the two decisions with online signals. As
shown in Figure~\ref{m:fig:pipeline}, it uses attention to retain
visual KV positions and attention-output reconstruction to assign their
precision under a layer byte budget.

After each layer computes its first decoding query's attention output,
\Ours compresses visual positions $V$. Text positions $P$ keep their
native precision; retained entries preserve their logical positions.
NaVid and NaVILA rebuild their caches at each navigation decision,
while StreamVLN compresses each new visual segment once and reuses
earlier compressed segments until its window reset
\cite{zhang2024navid,cheng2025navila,wei2025streamvln}.

Attention-based eviction keeps the entries that queries attend to most;
H2O, SnapKV, and TOVA read this attention over past decoding steps, a
prompt window, and the current query
\cite{zhang2023h2o,li2024snapkv,oren2024tova}. We transfer this
principle to VLN: the first decoding query, which begins the
action, scores each visual position by its mean attention over $H$
heads,
\begin{equation}
 s_i=\frac{1}{H}\sum_{h=1}^{H}p_{hi}^{\mathrm{dec}},\qquad i\in V,
 \label{m:eq:retention-score}
\end{equation}
where $p_{hi}^{\mathrm{dec}}$ is head $h$'s attention to $i$. Only
visual positions compete, so the instruction is never deleted, and the
budget counts bytes: for a per-layer visual-KV budget $B$, we keep the
highest-attention positions that fit $3B$ at FP16 cost, then drop the
lowest-attention ones until all-INT4 storage fits $B$, which yields
the retained set $S$.

\begin{figure*}[t]
\centering
\input{figures/fig2_overview}\par
\vspace{-0.5pt}
{\setlength{\unitlength}{\linewidth}\small
\begin{picture}(1,0.03)
\put(0.13636,0){\makebox(0,0)[b]{\DQRBadge{D} vs.\ \DQRBadge{R}, Spearman $\rho=-0.134$}}
\put(0.46970,0){\makebox(0,0)[b]{\DQRBadge{D} vs.\ \DQRBadge{Q}, Spearman $\rho=-0.136$}}
\put(0.80303,0){\makebox(0,0)[b]{\DQRBadge{Q} vs.\ \DQRBadge{R}, Spearman $\rho=0.345$}}
\end{picture}}
\caption{\textbf{Pairwise Views of Operation-Specific Ranking Profiles.}
Each point is one operation's ranking profile in one of the 48 NaVILA
states, in a shared metric-MDS embedding: \DQRBadge{D} as orange
circles, \DQRBadge{Q} as blue triangles, and \DQRBadge{R} as teal
squares. Ellipses show 80\% Gaussian covariance contours; gray lines in
the \DQRBadge{Q} vs.\ \DQRBadge{R} panel connect profiles from the same
state. Each side strip gives the measured agreement: within-block Spearman correlations of the 384
state--blocks (bars), the 48 state means (dots), their mean $\rho$
(line), and the share of resolved group pairs ordered oppositely.}
\label{m:fig:ranktriangle}
\end{figure*}

\subsection{Precision Allocation with Reconstruction Loss}
\label{m:sec:store}\label{m:sec:allocation-online}
\noindent\textbf{Reconstruction Objective.}\quad
We evaluate bit-width assignments $b=(b_i)_{i\in S}$, with
$b_i\in\{4,8,16\}$ (INT4, INT8, or FP16), by their attention-output
error. The probes are the last three prompt queries and the first
decoding query; fixed weights $w_j$ emphasize the latter.
Let $o_{hj}(b)$ be the output of head $h$ on probe query $j$, using
native-precision text and the reconstructed visual keys and values, and
let $o^{*}_{hj}$ be the output of the uncompressed FP16 cache before
retention. The error on probe $j$ is
\begin{equation}
 \ell_j(b)=\frac{\sum_h\|o_{hj}(b)-o^{*}_{hj}\|_2^2}
      {\sum_h\|o^{*}_{hj}\|_2^2},
 \label{m:eq:online-objective}
\end{equation}
and the loss is $L(b)=\sum_j w_j\,\ell_j(b)$. With $S$ fixed, this loss
varies only through the precision assignment. It captures value rounding
and attention changes caused by key rounding, using existing queries
without reference actions or model training.

\noindent\textbf{Budget-Feasible Initialization.}\quad
The visual-KV byte cost $c(b)$ includes payloads, metadata, and position
indices. We use FP16 throughout $S$ if it fits $B$; otherwise, all
positions start at INT8, the lowest-attention positions move to INT4
until the cache fits, and remaining bytes upgrade the highest-attention
positions. This gives the initial layout $b^{0}$.

\noindent\textbf{Reconstruction-Guided Exchanges.}\quad
Starting from $b^{0}$, we refine which positions receive higher precision
while preserving the number at each tier. An exchange swaps the
precisions of two positions at adjacent tiers (INT4 and INT8, or
INT8 and FP16); candidates pair each of the four highest-attention
positions at the lower tier with each of the four lowest-attention
positions at the higher tier. An exchange to $b'$ is
admissible only if
\begin{equation}
 c(b')\le c(b^{0}),\quad L(b')<L(b),\quad
 \ell_j(b')\le\ell_j(b^{0})\;\forall j.
 \label{m:eq:exchange-guard}
\end{equation}
Each round applies the admissible exchange with the lowest loss and
re-evaluates the candidates against the current assignment; allocation
stops after four rounds or when no exchange is admissible. No probe query
is reconstructed worse than under the initial layout.
Algorithm~\ref{m:alg:ours} in Appendix~\ref{a:sec:closedloop-procedure}
gives the complete procedure; the appendix also details the exact
output computation.

%% file: figures/fig2_overview.tex
\includegraphics[width=\linewidth]{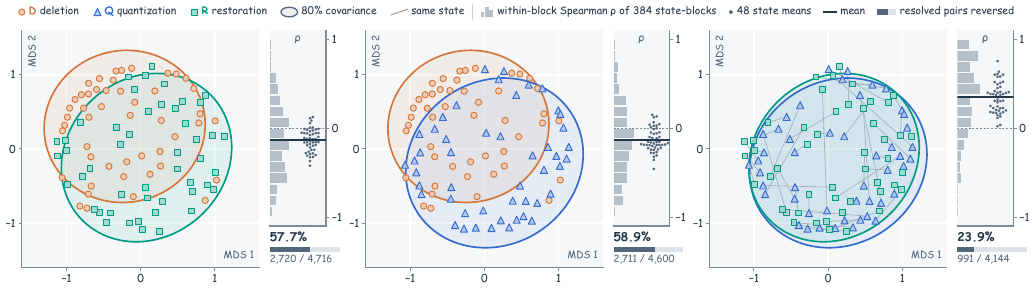}%

%% file: sec/5_experiments.tex
\section{Experiments}
\label{m:sec:experiments}\label{m:sec:closedloop}
\subsection{Experimental Setup}
\label{m:sec:protocol}\label{m:sec:closedloop-protocol}
We use released NaVid, NaVILA, and StreamVLN models without fine-tuning
\cite{zhang2024navid,cheng2025navila,wei2025streamvln} and run all
experiments on multiple NVIDIA RTX~3090 and RTX~4090 GPUs.
Appendices~\ref{a:sec:offline-allocation},
\ref{a:sec:native-sameinfo}, and~\ref{a:sec:closedloop} give the
protocols and statistical details.

\noindent\textbf{Offline Interventions.}\quad
We use R2R-CE states \cite{krantz2020vlnce}.
The NaVILA-LLaMA3-8B-8F study uses
48 states from 16 training scenes, with 64 groups per state: one frame's
KV in four consecutive layers per group. Deleting, quantizing, and
restoring every group in turn gives 9,216 single-group interventions,
each scored three times. Another 24 states from eight scenes test
precision protection. Native full-cache comparisons use 25 val-unseen
states from ten scenes per framework and evaluate eleven allocation
rules at two budgets with matched operation counts and bytes. Metrics
are reference-action NLL and rank correlation.

\noindent\textbf{Closed-Loop Navigation.}\quad
We evaluate the three agents on the
1,839 episodes of R2R-CE val-unseen and the 1,223 English (en-US)
episodes of RxR-CE val-unseen \cite{krantz2020vlnce,ku2020rxr}.
Each agent generates and
executes actions, with later observations determined by its trajectory.
For every framework and dataset, \Ours is compared with a local
uncompressed (native) run on the same episode IDs, giving six paired
conditions, 18,372 episode executions, and more than 0.7 million
prediction calls. We report success rate (SR),
success weighted by path length (SPL) \cite{anderson2018evaluation},
navigation error (NE), stored visual-KV bytes, and SR retention relative
to the native run; every contrast is paired by episode, with exact
McNemar tests for SR and bootstrap intervals over episodes and scenes.
All conditions use a nominal visual-KV
compression setting of approximately 18$\times$: NaVid uses an 8\,MiB
visual-KV cap, and NaVILA and StreamVLN cap each layer's stored visual
bytes at 1/18 of their native 16-bit size, with one setting per
framework for both datasets.

\noindent\textbf{Compared Methods.}\quad
VLN-specific efficiency methods
\cite{zhang2025uninavid,lu2026stepnav,zheng2025efficientvln,zheng2026vlncache,zheng2026freqcache}
act on the model's input or forward computation rather than on its
stored KV; they complement \Ours and have no counterpart at a matched
byte budget. We therefore compare with general KV-cache compression:
four measured shared rankings and five adapted scores offline, and TOVA
eviction \cite{oren2024tova} in closed loop on NaVid.

\input{figures/fig3_scene_comparison}
\input{sec/table_score_nll}

\subsection{Different Operations Favor Different Cache Entries}
\label{m:sec:mismatch}
The eight frame groups of a layer block compete for the same operation
slots, so we compare rankings within blocks. In Figure~\ref{m:fig:ranktriangle},
\DQRBadge{Q} and \DQRBadge{R} partly agree with a mean Spearman
correlation of $\rho=0.345$, whereas \DQRBadge{D} is weakly
anticorrelated with \DQRBadge{Q} and \DQRBadge{R}, at $\rho=-0.136$
and $-0.134$.
The \DQRBadge{D} reversals are not near-ties and appear in all 48
states:
among pairs whose differences exceed a fixed loss resolution for both
labels, 58.9\% of \DQRBadge{D}/\DQRBadge{Q} pairs and 57.7\% of
\DQRBadge{D}/\DQRBadge{R} pairs are ordered oppositely, against 23.9\% of
\DQRBadge{Q}/\DQRBadge{R} pairs, as detailed in
Appendix~\ref{a:sec:currentranks}.

The disagreement changes how a precision budget should be spent.
In 24 further states, all groups are retained: one group per block is
stored at KC8 and the other seven at KC2, using the same quantizer and
bytes. Selecting the KC8 group by \DQRBadge{R} instead of \DQRBadge{D}
lowers mean NLL from 0.0514 to 0.0424, a reduction of 17.6\%, with
improvements in all eight scenes.
Action fields account for 98.0\% of the gain, as detailed in
Appendix~\ref{a:sec:currentranks}.

\subsection{Separate Rankings Improve Equal-Budget Allocation}
\label{m:sec:value}
On the 48 training-scene states, with deletion decisions and precision
counts fixed, Table~\ref{m:tab:allocation} of
Appendix~\ref{a:sec:offline-allocation} shows that \DQRDirect{} reduces
reference-action NLL on NaVILA by 10.7\% and 12.5\%
at two budgets relative to reusing the \DQRBadge{D} ranking for every operation,
with improvements in all 16 scenes. Swapping the rankings
assigned to different operations also worsens the tested allocations in
Appendix~\ref{a:sec:roleswap}, supporting their distinct roles.

\input{sec/table2_frameworks}

Across the three frameworks, we compare native complete-prompt caches
at two budgets, with B2 tighter than B1. Within each setting, all rules
use the same operation counts and bytes.
As controls, \DQRShared{D}, \DQRShared{Q}, and \DQRShared{R} each reuse
one measured ranking for all operations, and Equal fusion averages their
percentile ranks into one ordering. In Table~\ref{m:tab:value} and
Figure~\ref{m:fig:scene-comparison}, \DQRDirect{} has lower mean NLL than
every shared ranking in all six settings. Its reduction is 2\%--11\%
against the strongest, \DQRShared{D}; this reduction is significant
at Holm $p<0.05$ in three settings and stays positive with any single
scene removed. Against \DQRShared{Q} and \DQRShared{R} the reduction is
43\%--44\%, so the ranking assigned to deletion matters most.

We also adapt the scores of five representative methods, which cover
head- and layer-aware allocation, modality-aware selection, visual
diversity, and output sensitivity: VL-Cache, Ada-KV, MixKV, OBCache,
and Layer-DefensiveKV
\cite{tu2024vlcache,feng2024ada,liu2025mixkv,gu2025obcache,feng2025taming}.
Because \DQRDirect{} uses interventions and reference actions on the
evaluated states, we treat it as an oracle: at every model--budget
setting, it reduces NLL by 16\%--38\% relative to the strongest adapted
score, and it is below each of the five scores in all 30 paired
comparisons, 25 of which pass Holm correction. Both ingredients of the
oracle contribute: measuring an operation's effect instead of attention
usage helps even within one shared ranking, as \DQRShared{D} is below
every adapted score in all six settings, and matching rankings to
operations lowers NLL further in every setting. Allocation rules and
paired statistics are in
Appendices~\ref{a:sec:offline-allocation} and~\ref{a:sec:native-sameinfo}.
In Appendix~\ref{m:app:online}, 47 scores available before action
generation and their fitted combinations do not reliably recover the
\DQRBadge{D}, \DQRBadge{Q}, and \DQRBadge{R} rankings, so closing this
headroom needs new signals of an operation's effect, beyond how much an
entry is attended to. \Ours applies this principle with online
signals: its offline port in Table~\ref{m:tab:value} attains the lowest
average NLL of all inference-time rules and is below every adapted
score in five of six settings.
\label{m:sec:recovery}

\subsection{Navigation Success under Compression}
\label{m:sec:results}\label{m:sec:paired}
At the nominal 18$\times$ visual-KV compression setting, \Ours retains
95.67\%--101.97\% of native SR across all six framework--dataset
conditions, 98.82\% on average, as reported in
Table~\ref{m:tab:frameworks}. SR stays within 1.8 points of native in
every condition and exceeds it on RxR-CE for NaVid and NaVILA; none of
the six paired differences is significant (exact McNemar test,
$p\ge0.13$). SPL
changes share the sign of the SR change in every condition, ranging
from $-2.14$ to $+1.01$ points, and NE changes by $-0.35$ to
$+0.15$\,m. The references are strong: on R2R-CE, our native runs match
or exceed the published SR of all three frameworks.
Appendix~\ref{a:sec:closedloop-results} lists these values, plots
storage against SR retention, and reports OSR, nDTW, and sDTW
\cite{ilharco2019ndtw} for all six conditions.

\noindent\textbf{Comparison with Eviction Alone.}\quad
To isolate mixed precision, we run TOVA \cite{oren2024tova} on
NaVid under the same 8\,MiB cap and attention ranking, keeping
retained entries at FP16 (Table~\ref{m:tab:eviction}). On
the same 1,839 R2R-CE episodes, eviction alone has 38.06\% SR and
33.35\% SPL, vs.\ 39.64\% and 34.33\% for \Ours, which recovers nearly
half of the SR lost to eviction.

\begin{table}[t]
\centering\small
\caption{\textbf{Mixed Precision Stores Three Times as Many Entries as
Eviction Alone.} Results for NaVid on 1,839 R2R-CE episodes. The two
compressed configurations use the same 8\,MiB cap, attention ranking,
and random seeds. Pos. denotes the number of visual positions stored per
layer.}
\label{m:tab:eviction}
\setlength{\tabcolsep}{3.2pt}
\begin{tabular}{lrlrrrr}
\toprule
Method & Pos. & Precision & MiB & SR $\uparrow$ & SPL $\uparrow$ & NE $\downarrow$\\
\midrule
Native & 287 & FP16 & 143.72 & 41.44 & 36.39 & 5.67\\
TOVA \cite{oren2024tova} & 15 & FP16 & 7.50 & 38.06 & 33.35 & 5.85\\
\rowcolor{TableOurs}
\Ours & 47 & INT8\,/\,INT4 & 7.96 & \textbf{39.64} & \textbf{34.33} & \textbf{5.79}\\
\bottomrule
\end{tabular}
\end{table}

For NaVid, the benefit of compression grows with episode length. We
split each
condition's episodes into thirds by the length of their reference path,
which neither run influences. From the shortest to the longest third,
NaVid's SR difference rises from $-3.92$ to $+1.30$ points on R2R-CE
and from $-1.23$ to $+4.66$ points on RxR-CE. Pooled over both
datasets, it grows by 2.67 points per standard deviation of path length
with permutation $p=0.002$, and it persists at $p=0.007$ when episode
difficulty, estimated from the other two frameworks' native outcomes on
the same episodes, is held fixed. NaVILA and StreamVLN show no such
trend, at $p=0.64$ and $0.90$ respectively, as detailed in
Appendix~\ref{a:sec:closedloop-length}. RxR-CE
reference paths average 14.5\,m versus 9.6\,m on R2R-CE, consistent
with NaVid's higher retention on RxR-CE.

We attribute this pattern to stale visual history that dilutes
attention. NaVid encodes
every past frame into its prompt, four tokens each, so late in a long episode most
visual entries come from views the agent has already left. Each
receives little attention, but together they can hold a large share of
a head's attention and blend stale views into the current decision.
Under NaVid's 8\,MiB cap, \Ours keeps the 47 highest-attention entries
per layer and attention is renormalized over them, which in long
episodes mainly removes stale views.

Equation~\eqref{m:eq:delete-local} extends to this case. Deleting
entries $\mathcal E$ with attention mass
$\varepsilon=\sum_{i\in\mathcal E}p_i$ and attention-weighted mean
$\bar v_{\mathcal E}=\varepsilon^{-1}\sum_{i\in\mathcal E}p_iv_i$
changes the output exactly by
\begin{equation}
 o_{-\mathcal E}-o=\frac{\varepsilon}{1-\varepsilon}\,(o-\bar v_{\mathcal E})
 =\varepsilon\,(o_{-\mathcal E}-\bar v_{\mathcal E}).
 \label{m:eq:delete-set}
\end{equation}
For an action-logit margin $m$, the first-order change is
$\Delta m\approx\varepsilon\,(\nabla_o m)^{\top}(o_{-\mathcal E}-\bar v_{\mathcal E})$:
the deleted mass times the evidence gap between retained and deleted
entries. Let
$\mathcal E$ hold $n$ stale entries whose exponentiated logits
$a_i=\exp(q^\top k_i/\sqrt d)$ average $\bar a$, and let the remaining
positions, including text, contribute $A=\sum_{i\notin\mathcal E}a_i$.
Then
\begin{equation}
 \varepsilon(n)=\frac{n\bar a}{A+n\bar a},
 \label{m:eq:stale-mass}
\end{equation}
which approaches one as $n$ grows, even when each stale entry receives
little attention: the native output is pulled
toward $\bar v_{\mathcal E}$, the same flattening that
makes softmax attention lose focus on long inputs
\cite{chiang2022overcoming,nakanishi2025scalable,velickovic2025softmax}. A cap of fixed size
removes this mass, so for a fixed evidence gap the gain grows with the
history, as derived in Appendix~\ref{a:sec:closedloop-length}.
Consistent with this, only NaVid's native cache grows with the
episode, from 211 to 337\,MiB per call across the RxR-CE thirds, and
the trend follows path rather than instruction length.

\subsection{Storage and Resource Cost}
\label{m:sec:cost}\label{m:sec:closedloop-scope}\label{m:sec:analysis}
After the full prefill, \Ours stores the visual KV reported in
Table~\ref{m:tab:frameworks}, with no cap violation in the byte
audits. Table~\ref{m:tab:eviction} shows why both
operations are needed at NaVid's 8\,MiB cap: FP16 storage holds only 15
visual positions per layer, whereas \Ours retains 47 using mixed
precision. Quantization alone
is also insufficient: storing all 287 input positions at INT4 would
require about 1.37 million bytes per layer, 5.2 times the cap. Deletion makes the cache fit; precision
allocation keeps three times as many entries within it.

The allocator reuses queries the model has already computed and needs
no additional forward pass, training, or reference action. Peak GPU
allocation is unchanged on NaVILA and falls by up to 1.4\,GiB
elsewhere, as weights and the full-precision prefill dominate it. In
our implementation, quantization and allocation add about
1.0--1.4\,s per prediction call
(Appendix~\ref{a:sec:closedloop-runtime}). With StreamVLN's cross-step
KV reuse \cite{wei2025streamvln}, each visual segment is compressed
once and its storage savings persist across steps.

%% file: figures/fig3_scene_comparison.tex
\begin{figure*}[t]
\centering
\includegraphics[width=\textwidth]{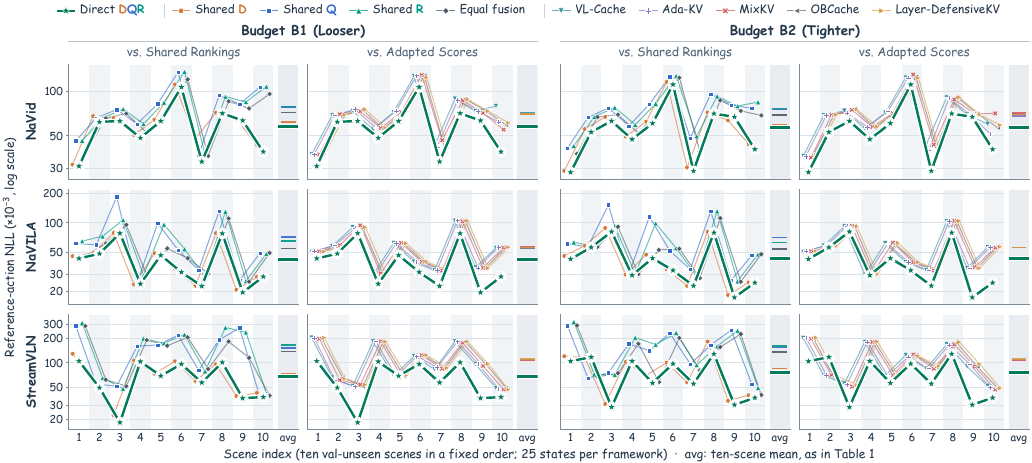}
\caption{\textbf{Operation-Specific Allocation across Backbones and Budgets.}
Each row is one framework, and each panel plots reference-action NLL,
where lower is better, for ten scenes in a common fixed order. For each
budget, the first column compares \DQRDirect{} with four shared-ranking
rules and the second compares it with five adapted scores. All
comparisons match operation counts and bytes.}
\label{m:fig:scene-comparison}
\end{figure*}

%% file: sec/table_score_nll.tex
\begin{table*}[t]
\centering\small
\caption{\textbf{Matching Rankings to Operations Gives the Lowest NLL in
Every Setting, and \Ours Leads the Inference-Time Rules.}
Reference-action NLL ($\times10^{-3}$) of eleven
allocation rules on three frameworks at two budgets; each entry is the
mean over ten val-unseen scenes, and all rows of a setting share its
states, operation counts, and bytes. Measured rules are oracles that use
intervention responses on the evaluated states; inference-time rules,
including \Ours under the offline protocol of
Appendix~\ref{a:sec:offline-opkv}, do not. Rank: mean rank within the
block over the six settings. Headroom: \DQRDirect{}'s relative reduction
of the row's Avg. Bold: best in block; underlined: second best among
inference-time rules; ($\downarrow$): lower is better.}
\label{a:tab:score-nll}\label{m:tab:value}
\setlength{\tabcolsep}{3.8pt}
\newcommand{\lowerbetter}[1]{\multicolumn{1}{c}{#1\,($\downarrow$)}}
\begin{tabular}{llrrrrrrrrr}
\toprule
& & \multicolumn{2}{c}{NaVILA} & \multicolumn{2}{c}{StreamVLN} &
\multicolumn{2}{c}{NaVid} & & & \\
\cmidrule(lr){3-4}\cmidrule(lr){5-6}\cmidrule(lr){7-8}
Signal & Rule & \lowerbetter{B1} & \lowerbetter{B2} & \lowerbetter{B1} & \lowerbetter{B2} &
\lowerbetter{B1} & \lowerbetter{B2} & \lowerbetter{Avg.} & \lowerbetter{Rank} & Headroom (\%)\\
\midrule
Measured (oracle) & \DQRShared{D} & 43.19 & 45.14 & 73.37 & 85.50 & 62.13 & 59.03 & 61.39 & 2.0 & 6.6\\
 & \DQRShared{Q} & 72.35 & 70.71 & 151.45 & 154.01 & 78.78 & 75.48 & 100.46 & 4.3 & 42.9\\
 & \DQRShared{R} & 65.88 & 63.33 & 165.08 & 162.15 & 79.33 & 76.56 & 102.05 & 4.7 & 43.8\\
 & Equal fusion & 54.76 & 54.43 & 137.70 & 136.41 & 71.89 & 69.45 & 87.44 & 3.0 & 34.4\\
 & \DQRDirect{} & \textbf{42.14} & \textbf{43.08} & \textbf{67.43} & \textbf{76.04} & \textbf{58.20} & \textbf{57.14} & \textbf{57.34} & \textbf{1.0} & --\\
\midrule
Inference-time & VL-Cache \cite{tu2024vlcache} & 55.92 & \underline{56.01} & 110.42 & 109.54 & 72.02 & 69.62 & 78.92 & 4.0 & 27.3\\
 & Ada-KV \cite{feng2024ada} & 56.13 & 56.21 & 110.32 & 109.31 & 70.65 & \textbf{68.39} & \underline{78.50} & 3.5 & 27.0\\
 & MixKV \cite{liu2025mixkv} & 56.56 & 56.41 & \underline{108.74} & \underline{108.72} & \underline{69.98} & 71.28 & 78.61 & 4.0 & 27.1\\
 & OBCache \cite{gu2025obcache} & \underline{55.86} & 56.28 & 110.13 & 109.21 & 70.22 & 69.99 & 78.61 & \underline{3.3} & 27.1\\
 & Layer-DefensiveKV \cite{feng2025taming} & 56.15 & 56.35 & 110.94 & 111.74 & 70.24 & 69.89 & 79.22 & 5.0 & 27.6\\
\rowcolor{TableOurs}
 & \Ours (ours) & \textbf{55.74} & \textbf{55.84} & \textbf{105.61} & \textbf{106.13} & \textbf{69.33} & \underline{69.12} & \textbf{76.96} & \textbf{1.2} & 25.5\\
\bottomrule
\end{tabular}
\end{table*}

%% file: sec/table2_frameworks.tex
\begin{table*}[!t]
\centering\small
\caption{\textbf{\Ours Retains 95.67\%--101.97\% of Native SR at a Nominal
Visual-KV Compression of About 18$\times$.}
Closed-loop val-unseen results of three frameworks without compression
(first row of each pair, the local native run) and with \Ours, on the
same episodes: 18,372 episode executions in total. KV: mean visual KV
stored per prediction call; Comp.: its reduction relative to the
uncompressed size of the same calls. Ret.: \Ours SR as a percentage of
native SR; NE is in meters. $^\dagger$NaVid's uncompressed size comes
from the native run; its 8\,MiB cap is absolute, so its reduction grows
with history length.}
\label{m:tab:frameworks}
\setlength{\tabcolsep}{4.6pt}
\begin{tabular}{lrr<{\hspace{2.5pt}}rrrrcrr<{\hspace{2.5pt}}rrrr}
\toprule
& \multicolumn{6}{c}{R2R-CE val-unseen (1,839 episodes)} & &
\multicolumn{6}{c}{RxR-CE val-unseen, en-US (1,223 episodes)}\\
\cmidrule(lr){2-7}\cmidrule(l){9-14}
Framework & KV (MiB) & Comp. & SR $\uparrow$ & Ret. & SPL $\uparrow$ & NE $\downarrow$ & &
KV (MiB) & Comp. & SR $\uparrow$ & Ret. & SPL $\uparrow$ & NE $\downarrow$\\
\midrule
NaVid \cite{zhang2024navid} & 143.72 & -- & 41.44 & -- & 36.39 & 5.67 &  & 295.81 & -- & 47.91 & -- & 38.23 & 7.25\\
\rowcolor{TableOurs}
\quad+\,\Ours & 7.96 & \textbf{18.1$\times$}\rlap{$^\dagger$} & 39.64 & \textbf{95.67} & 34.33 & 5.79 &  & 7.96 & \textbf{37.2$\times$}\rlap{$^\dagger$} & 48.49 & \textbf{101.19} & 38.34 & 6.89\\
\addlinespace[2pt]
NaVILA \cite{cheng2025navila} & 196.00 & -- & 54.00 & -- & 49.47 & 5.21 &  & 196.00 & -- & 54.05 & -- & 47.00 & 5.96\\
\rowcolor{TableOurs}
\quad+\,\Ours & 10.88 & \textbf{18.0$\times$} & 53.89 & \textbf{99.80} & 49.40 & 5.21 &  & 10.88 & \textbf{18.0$\times$} & 55.11 & \textbf{101.97} & 48.00 & 5.98\\
\addlinespace[2pt]
StreamVLN \cite{wei2025streamvln} & 101.25 & -- & 57.37 & -- & 51.23 & 4.78 &  & 111.31 & -- & 59.28 & -- & 49.15 & 5.36\\
\rowcolor{TableOurs}
\quad+\,\Ours & 5.59 & \textbf{18.1$\times$} & 55.68 & \textbf{97.06} & 49.59 & 4.88 &  & 6.15 & \textbf{18.1$\times$} & 57.65 & \textbf{97.24} & 47.01 & 5.51\\
\bottomrule
\end{tabular}
\end{table*}

%% file: sec/6_conclusion.tex
\section{Conclusion}
\label{m:sec:conclusion}
We reveal a key limitation of hybrid KV-cache compression in
vision-and-language navigation: deletion and quantization favor
different cache entries, so a shared importance ranking misallocates the
byte budget. We explain this mechanism theoretically, and an
operation-specific offline oracle exposes the untapped headroom,
lowering reference-action NLL by 16\%--38\% relative to the strongest of
five adapted scores at matched operation counts and bytes. Building on
this finding, we propose \Ours, a training-free method that retains
entries by attention and allocates their precision by attention-output
reconstruction, using only queries the model has already computed.
Across NaVid, NaVILA, and StreamVLN on R2R-CE and RxR-CE, \Ours retains
95.67\%--101.97\% of native navigation success at approximately
18$\times$ nominal visual-KV compression. On NaVid, where stale history
frames dilute attention, its gain grows with path length, reaching
$+4.66$ points of success rate over native on the longest third of
RxR-CE episodes. These results argue for moving KV-cache compression
from shared rankings to operation-specific decisions: assessing an
entry's retention value and precision need separately makes better use
of a bounded visual cache while preserving navigation success under
heavy compression.

%% file: sec/7_llm_usage.tex
\section*{LLM Usage Statement}
Claude (Anthropic) assisted in writing the code for the experiments;
 the authors checked this code. 
GPT (OpenAI) was  used to proofread the paper, in particular the abstract.
GPT (OpenAI) was also used to obtain review-style feedback on drafts. 
All scientific claims, results, and the final text are the authors' responsibility.

%% file: sec/S0_overview.tex
\section*{Overview}
This supplementary material gives the protocols, controls, and complete
results behind every claim of the main paper. The highlights below list
the main findings with the appendix that supports each one.

\begin{enumerate}[leftmargin=*,label=\textbf{\arabic*.},itemsep=2pt,topsep=3pt]
\item \textbf{Deletion and precision prefer different entries}
(Appendix~\ref{a:sec:currentranks}). \DQRBadge{D}/\DQRBadge{Q} and
\DQRBadge{D}/\DQRBadge{R} rankings reverse in all 48 of 48 NaVILA states,
on 58.9\% and 57.7\% of resolved group pairs. Protecting the highest-ranked
group by \DQRBadge{R} instead of \DQRBadge{D} lowers NLL by 17.6\%, in
all eight scenes (Figure~\ref{a:fig:protection}).
\item \textbf{Each operation needs its own ranking}
(Appendices~\ref{a:sec:offline-allocation} and~\ref{a:sec:native-sameinfo}).
\DQRDirect{} is below every shared ranking in all 24 cross-model
comparisons, and exchanging the rankings of two operations raises NLL in
16 of 16 scenes for every tested exchange.
\item \textbf{Large headroom over existing scores}
(Appendix~\ref{a:sec:native-sameinfo}). The oracle lowers NLL by
16\%--38\% relative to the strongest of five adapted scores and is below
every score in all 30 paired comparisons, 25 of which pass Holm
correction. Measuring operation effects recovers 80\% of this gap and
matching rankings to operations supplies the rest
(Figure~\ref{a:fig:headroom}).
\item \textbf{\Ours leads the inference-time rules offline}
(Appendix~\ref{a:sec:offline-opkv}). Without oracle information, it has
the lowest average NLL and the best mean rank (1.2) of six
inference-time rules, ranking first in five of six settings.
\item \textbf{Navigation success is preserved at about 18$\times$
compression} (Appendix~\ref{a:sec:closedloop}). Over 18,372 closed-loop
episode executions, \Ours retains 95.67\%--101.97\% of native SR with a
single configuration per framework (Table~\ref{a:tab:config}) and no
byte-cap violation; under NaVid's cap, mixed precision keeps 47 entries
per layer, about three times as many as FP16 storage alone could hold.
\item \textbf{The gain grows with episode length on NaVid}
(Appendix~\ref{a:sec:closedloop-length}). \Ours exceeds native SR by
4.66 points on the longest third of RxR-CE episodes, and the trend over
path length is significant pooled ($p=0.002$) and after controlling for
episode difficulty ($p=0.007$) (Figure~\ref{a:fig:length}).
\item \textbf{Theory matches the measurements}
(Appendices~\ref{m:app:online} and~\ref{a:sec:local-analysis}). An explicit
three-entry example reverses the deletion and precision rankings under the
same attention, and Proposition~\ref{m:prop:single-ranking} states when
one ranking suffices. Forty-seven pre-generation scores do not recover
the measured rankings, which is why \Ours evaluates precision changes
directly with the model's own queries.
\end{enumerate}

\noindent\textbf{Organization.}\quad
Appendix~\ref{a:sec:offline-allocation} details the offline
intervention protocol, ranking disagreement, and allocation controls on
NaVILA; Appendix~\ref{a:sec:native-sameinfo} extends them to NaVid,
NaVILA, and StreamVLN with full statistics;
Appendix~\ref{a:sec:closedloop} gives the online implementation, byte
accounting, and complete closed-loop results;
Appendix~\ref{m:app:online} tests whether pre-generation scores recover
the measured rankings; and Appendix~\ref{a:sec:local-analysis} gives the
derivations.

%% file: sec/A_offline_protocol.tex
\section{Offline Measurements and Allocation Controls}
\label{a:sec:offline-allocation}
This appendix supplies the measurement protocol and controls for
Sections~\ref{m:sec:measure}, \ref{m:sec:mismatch},
and~\ref{m:sec:value}. The cross-model results are reported in
Appendix~\ref{a:sec:native-sameinfo}; the ranking-recovery test with
pre-generation scores is in Appendix~\ref{m:app:online}.

\subsection{States, References, and Quantization}
A state fixes the instruction, visual history, and prompt before the
next action. All conditions share the model parameters, reference
action, and token history used to score that action. We report mean
teacher-forced NLL over non-EOS reference tokens; the navigation STOP
action remains scored. This continuous metric measures changes in
reference support even when the decoded action is unchanged.

The main NaVILA ranking study uses 48 states from 16 scenes, with three
states per scene. A group contains one frame's visual keys and values
in four consecutive layers, giving eight groups per block and 64 groups
per state. The equal-byte protection comparison uses 24 states from
eight scenes. The native full-cache comparison uses 25 states from ten
scenes per model. These cohorts are reported separately because their
reference and replay protocols differ.

In the NaVILA prefix protocol, the reference is the model's KC8 greedy
action. KC8 and FP16 produce the same complete action on all 48 states.
Each condition starts from the same FP16 source, compresses the visual
prefix, and replays the remaining prompt and fixed reference tokens.
Text and special positions are protected; deletion masks visual entries
without renumbering their logical positions. Low-bit values are rounded
and reconstructed in FP16 for replay. Reported bytes describe the packed
representation, including metadata, rather than the replay tensors.

KC formats use affine per-channel keys over position blocks and
per-position values. The key block size is 32; for each NaVILA frame,
196 positions form six full blocks and one block of four. Minima and
steps are stored in FP16 and rounded before quantization. Parameters
remain fixed during restoration, and key metadata remains live while a
block contains any quantized entry. \DQRBadge{D} deletes a group from a
KC8 background, \DQRBadge{Q} lowers KC4 to KC2 in a KC4 background, and
\DQRBadge{R} raises KC2 to KC8 in a KC2 background, as defined in Eq.~\eqref{m:eq:dqr}. Each
response depends on its operation and background and can be signed.

The 64 groups yield 192 single-group interventions plus three uniform
baselines per state. Three technical repeats agree; their mean NLL
supplies each response. Technical repeats are not independent states.
The native protocol instead captures the complete-prompt cache and
scores the model's own uncompressed reference continuation without
replaying a prompt suffix.

\subsection{Ranking Disagreement and Protection}
\label{a:sec:currentranks}
We compute Spearman correlation globally over 64 groups and within each
eight-group block. Within-block correlations are averaged first within
a state and then across states. A group pair is resolved when both
response differences exceed $\tau=0.0002$ in absolute value; a reversal
means that the two differences have opposite signs.
Table~\ref{a:tab:currentranks} retains all three response comparisons.
We count states with at least one resolved reversal and pool the
numbers of reversed and resolved pairs.

\begin{table}[H]
\centering\small
\caption{\textbf{Rank Agreement and Resolved Reversals in 48 States.}}
\label{a:tab:currentranks}
\setlength{\tabcolsep}{3pt}
\begin{tabular}{@{}lrrrr@{}}
\toprule
& \multicolumn{2}{c}{Rank agreement ($\rho$)} &
\multicolumn{2}{c}{Resolved reversals}\\
\cmidrule(lr){2-3}\cmidrule(lr){4-5}
Pair & All groups & Within block & States & Reversed /\\
 & & & & resolved pairs\\
\midrule
\DQRBadge{D}/\DQRBadge{Q} & $-0.186$ & $-0.136$ & 48/48 & 2711/4600\\
\DQRBadge{D}/\DQRBadge{R} & $-0.164$ & $-0.134$ & 48/48 & 2720/4716\\
\DQRBadge{Q}/\DQRBadge{R} & $+0.440$ & $+0.345$ & 39/48 & 991/4144\\
\bottomrule
\end{tabular}
\end{table}
\DQRBadge{D}/\DQRBadge{Q} and \DQRBadge{D}/\DQRBadge{R} reversals occur
in every one of the 48 states, with reversed fractions of 58.93\% and
57.68\% among resolved pairs. \DQRBadge{Q}/\DQRBadge{R} reversals
occur in 39 states, with a fraction of 23.91\%.

Figure~\ref{m:fig:ranktriangle} includes all 144 operation--state profiles
from the 48-state cohort. Within each eight-group block, we compute
midranks, center and normalize them to unit length, then concatenate the
eight blocks with equal weight. We jointly embed the profiles
in two dimensions using metric multidimensional scaling (MDS) of their
Euclidean distances, without operation labels. All panels use the same
coordinates and scales; the \DQRBadge{Q}/\DQRBadge{R} panel links all 48 same-state pairs.
The normalized pairwise-distance error is 0.391, so the projection is
qualitative; ellipse overlap and line lengths do not quantify rank
correlations. Table~\ref{a:tab:currentranks} reports the original
within-state, within-block Spearman correlations.

\begin{figure}[H]
\centering
\includegraphics[width=\linewidth]{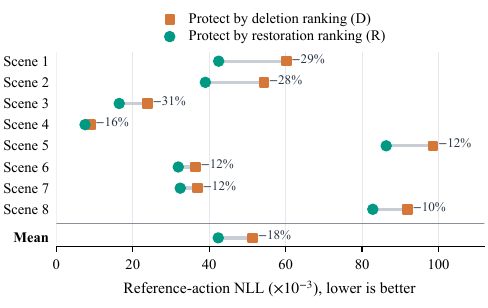}
\caption{\textbf{Protecting by the Restoration Ranking Helps in Every Scene.}
Each block keeps one group at KC8 and seven at KC2 on 24 NaVILA states;
only the ranking that chooses the KC8 group differs. Labels give the
relative NLL change.}
\label{a:fig:protection}
\end{figure}

For the 24-state protection comparison, each layer block retains one
group at KC8 and seven at KC2. Selecting the KC8 group by \DQRBadge{R}
instead of \DQRBadge{D} lowers mean NLL ($\times10^{-3}$ nats/token)
from 51.38 to 42.36 (17.6\%), with lower loss in every one of the eight
scenes (Figure~\ref{a:fig:protection}).
Action-field NLL falls from 123.05 to 100.95, so action fields
account for 98.0\% of the full NLL improvement: the gain concerns the
action content itself rather than the shared response template.

\subsection{Shared and Separate Allocation Rules}
The NaVILA prefix budgets assign deletion/KC2/KC4/KC8 counts of
$[1,1,5,1]$ at B1 and $[1,2,4,1]$ at B2 in every layer block. Their
represented visual-cache sizes are 53.40 and 50.34\,MiB. Selection
proceeds through deletion, KC2 assignment, and KC8 protection; selected
groups leave the candidate pool. All remaining groups use KC4.

\DQRShared{D} uses low \DQRBadge{D} for deletion and KC2, and high
\DQRBadge{D} for KC8. \DQRDirect{} uses low \DQRBadge{D}, low
\DQRBadge{Q}, and high \DQRBadge{R}, respectively. Unified fusion
supplies one weighted average of the
\DQRBadge{D}/\DQRBadge{Q}/\DQRBadge{R} percentile ranks for every
operation.
The development-selected assignment T chooses which response ranking
guides each operation. Fusion weights and T are selected separately for
each budget on 12 states from six development scenes, then fixed for the
48 evaluation states. Each evaluation state provides its own measured
responses. Both budgets select equal fusion weights; T selects
\DQRSequence{D}{R}{R} at B1 and \DQRSequence{D}{Q}{D} at B2. The search
includes 24 non-uniform assignments and 226 unified rules. \DQRDirect{}
and \DQRShared{D} are prespecified.

\begin{table}[t]
\centering\small
\caption{\textbf{Allocation with the Same Offline Labels on NaVILA.}
Mean reference-action NLL ($\times10^{-3}$) on 48 states; identical
operations, quotas, and bytes.}
\label{m:tab:allocation}
\begin{tabular}{lrr}
\toprule
Rule & B1 & B2\\
\midrule
\DQRShared{D} & 40.85 & 41.11\\
Unified \DQRBadge{D}/\DQRBadge{Q}/\DQRBadge{R} fusion & 65.32 & 65.15\\
Development-selected T & 37.41 & 36.12\\
\rowcolor{TableOurs}
\DQRDirect{} & \textbf{36.47} & \textbf{35.96}\\
\bottomrule
\end{tabular}
\end{table}
\DQRDirect{} lowers NLL relative to \DQRShared{D} by 10.7\% and 12.5\% at
B1 and B2, and improves in all 16 scenes at both budgets.
T improves in 15 scenes at B1 and all 16 at B2. We evaluate the complete
allocation jointly, because individual response labels need not add up to the loss
of a multi-group intervention.

\subsection{Exchanging Rankings between Operations}
\label{a:sec:roleswap}
These controls swap the rankings assigned to two operations while
preserving the counts and selection order. They start from T, the
assignment selected on the development scenes. Letters list the ranking
for deletion, KC2, and KC8, in that order. Identical letters can make
two swaps equivalent; Table~\ref{a:tab:roleswap} lists the distinct
controls. Every swap increases NLL in all 16 evaluation scenes, by up
to $61.5\times10^{-3}$ nats/token, so each ranking is useful for the
operation it measures.

\begin{table}[t]
\centering\small
\caption{\textbf{Swapping Rankings between Operations Hurts in Every Scene.}
Raw non-EOS NLL on the 48-state allocation cohort and its increase
relative to T, in $10^{-3}$ nats/token.}
\label{a:tab:roleswap}
\setlength{\tabcolsep}{5pt}
\begin{tabular}{@{}llrrr@{}}
\toprule
Budget & Rankings & NLL & $\Delta$ & Worse scenes\\
\midrule
B1 & T: \DQRSequence{D}{R}{R} & 37.41 & --- & ---\\
 & \DQRSequence{R}{D}{R} & 95.81 & $+58.398$ & 16/16\\
 & \DQRSequence{R}{R}{D} & 88.31 & $+50.902$ & 16/16\\
\midrule
B2 & T: \DQRSequence{D}{Q}{D} & 36.12 & --- & ---\\
 & \DQRSequence{Q}{D}{D} & 97.62 & $+61.493$ & 16/16\\
 & \DQRSequence{D}{D}{Q} & 41.06 & $+4.936$ & 16/16\\
\bottomrule
\end{tabular}
\end{table}

%% file: sec/B_offline_results.tex
\section{Cross-Model Offline Results}
\label{a:sec:native-sameinfo}
\subsection{Native Full-Cache Protocol}
NaVILA, StreamVLN, and NaVid each use 25 budget-feasible states from ten
scenes. NaVILA has 12 development states from six other scenes.
References are native uncompressed greedy continuations. Compression
starts after the complete prompt: every condition shares the initial
uncompressed logit, then teacher-forces the remaining reference tokens
at their original positions. NaVILA has ten scored non-EOS tokens,
nine affected by compression; StreamVLN has seven, six affected; NaVid
has twelve, eleven affected.

NaVILA uses an FP16 Llama3 backbone with 32 layers, 32 query heads, and
eight KV heads. StreamVLN uses BF16 Qwen2 with 28 layers, 28 query
heads, and four KV heads. NaVid uses FP16 Vicuna/LLaMA with 32 layers
and 32 query/KV heads. Head dimension is 128 throughout. Four-layer
blocks and eight temporal visual bundles give 64, 56, and 64 groups.
Text is protected. Grouped-query attention counts physical KV heads
once rather than charging each query head for a separate copy.

At each budget, shared rankings and adapted scores use \DQRDirect{}'s
actual per-state operation counts, selection order, and bytes. Counts
can change across states after budget adaptation. B2 is tighter than B1.
Mean full-prompt logical storage at B1/B2 is 73.637/70.859\,MB for
NaVILA, 31.364/30.213\,MB for StreamVLN, and 111.088/109.851\,MB for
NaVid; MB denotes $10^6$ bytes and includes representation metadata.
The per-scene comparisons in Figure~\ref{m:fig:scene-comparison} use these
same states, with scene indices following a fixed lexicographic order
of scene IDs across all methods, models, and budgets.

\begin{figure}[H]
\centering
\includegraphics[width=\linewidth]{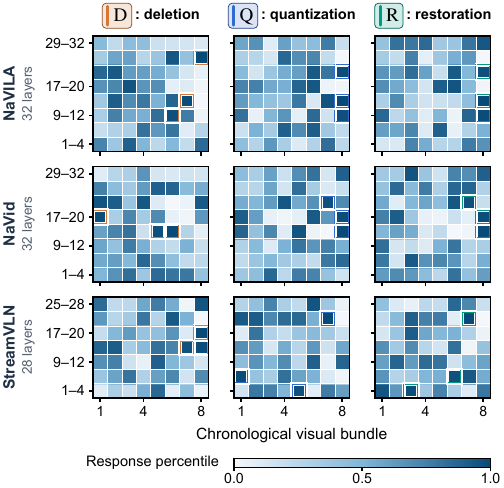}
\caption{\textbf{\DQRBadge{D}/\DQRBadge{Q}/\DQRBadge{R} Priorities across Navigation Frameworks.}
Each row shows one representative native-cache state. Colors indicate
response percentiles; outlines mark the top three groups.}
\label{a:fig:crossmodel-ranks}
\end{figure}

Figure~\ref{a:fig:crossmodel-ranks} shows one representative state per
framework from this native-cache cohort. For each framework, we select
the state whose three within-block correlations are closest to the
scene-averaged correlations in Euclidean distance. Each map shows within-state response
percentiles. The horizontal axis indexes chronological visual bundles:
sampled frames in NaVILA and partitions of visual positions in NaVid
and StreamVLN.

\subsection{Shared-Ranking Controls}
\DQRShared{D}, \DQRShared{Q}, and \DQRShared{R} each use one measured
response to fill all operation slots. Equal fusion averages the three
ascending percentile midranks. Low-ranked groups receive deletion and
KC2; the highest-ranked remaining groups receive KC8. These four rules
are fixed before evaluation and have access to the same offline
responses as \DQRDirect{}.
Table~\ref{a:tab:native-sameinfo} lists all 24 comparisons.

\input{sec/native_sameinfo_table}

\DQRDirect{} has lower mean NLL in all 24 comparisons. \DQRShared{D} is
the strongest shared rule at every model--budget point. All contrasts
retain positive mean gains when any single scene is removed. Against
\DQRShared{D}, \DQRDirect{} lowers mean NLL by
2.4\%/4.6\% on NaVILA, 8.1\%/11.1\% on StreamVLN, and 6.3\%/3.2\% on
NaVid at B1/B2, with lower NLL in 8, 10, 9, 8, 10, and 9 of the ten
scenes, respectively; three of these six contrasts pass Holm correction
(NaVILA at both budgets and NaVid at B1).

\subsection{Existing Scores under the Same Operations}
We retain the scoring functions of VL-Cache, Ada-KV, MixKV, OBCache,
and Layer-DefensiveKV and use each score to fill the same operation slots
as \DQRDirect{}. Finite non-recent token scores are summed within groups and
averaged over physical KV heads and four layers. Recent-position
protection is the primary ordering key, and the aggregated score
the secondary key; ties follow the frozen group order.

The method settings are fixed. VL-Cache uses post-vision queries,
density threshold 0.01, and recent fraction 0.1. Ada-KV uses a 32-query
window, kernel seven, max pooling, head floor 0.2, and GQA mean
aggregation. MixKV uses a 32-query window, kernel five, average pooling,
and per-model calibration on 12 development states; its carrier is
Ada-KV on StreamVLN and SnapKV on NaVILA/NaVid. OBCache uses its K-based
score with pre-softmax logits, window 64, kernel five, pre-reduction,
and safeguard 0.2. Layer-DefensiveKV uses window 32, kernel five, output
projection weights, and both CriticalKV stages. Score nonlinearities
and pooling are preserved when the allocation rule is replaced.

\begin{figure}[t]
\centering
\includegraphics[width=\linewidth]{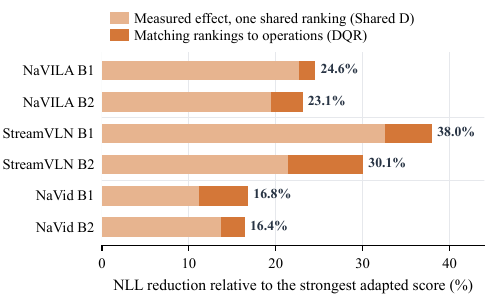}
\caption{\textbf{Where the Oracle Headroom Comes From.}
NLL reduction of \DQRDirect{} relative to the strongest of five adapted
scores in each setting, split into the part reached by one shared
measured ranking (\DQRShared{D}) and the part added by matching rankings
to operations. Operation counts and bytes are matched.}
\label{a:fig:headroom}
\end{figure}

Table~\ref{a:tab:score-nll} in the main text gives all means, and
Table~\ref{a:tab:statsP2_scoreops} reports all 30 paired comparisons.
\DQRDirect{} lowers mean NLL against every score at both budgets on
every model.
As an oracle, its reductions against the strongest score at each point
are 24.6\%/23.1\% for NaVILA, 38.0\%/30.1\% for StreamVLN, and
16.8\%/16.4\% for NaVid (Figure~\ref{a:fig:headroom}). \DQRShared{D}, which
uses the same measured responses as one shared ranking, recovers
92\%/84\%, 86\%/71\%, and 67\%/83\% of these gaps, respectively (80\%
pooled); matching rankings to operations supplies the rest. Both
ingredients therefore contribute: measuring each entry's operation
effect, rather than its attention usage, and assigning each operation
its own ranking.

\input{sec/score_comparison_statistics}

\subsection{\Ours in the Offline Allocation Protocol}
\label{a:sec:offline-opkv}
The \Ours row of Table~\ref{m:tab:value} applies the method's core idea to
this offline protocol, under \DQRDirect{}'s per-state operation counts
and bytes: an attention ranking selects the retained visual entries, and
an attention-output reconstruction loss over queries the model has
already computed assigns each retained entry's precision, as in the
online method. The port therefore needs neither reference actions nor
\DQRBadge{D}/\DQRBadge{Q}/\DQRBadge{R} responses.
Among the six inference-time rules of Table~\ref{m:tab:value}, it has the
lowest average NLL ($76.96\times10^{-3}$, against 78.50--79.22 for the
adapted scores) and the best mean rank (1.2): it ranks first in five of
the six settings and second in the remaining one (NaVid B2). Its
largest margins are on StreamVLN, 2.9\% and 2.4\% below the strongest
adapted score at B1 and B2.

\subsection{Statistical Analysis}
States are averaged within each scene and the ten scenes receive equal
weight. Tests are paired, two-sided exact sign flips over scenes.
The shared-ranking study uses separate Holm families of eight tests for
NaVILA and 16 for StreamVLN/NaVid. Score comparisons use separate
families of ten and 20 tests, respectively. Unadjusted 95\% intervals
use 10,000 scene-bootstrap resamples: seed 20261023 for NaVILA and the shared-ranking controls, and
seed 20261021 for StreamVLN/NaVid score comparisons.
The tables retain the original families and adjusted $p$ values.

%% file: sec/native_sameinfo_table.tex
\begin{table*}[t]
\centering\small
\caption{\textbf{\DQRDirect{} Is below Every Shared Ranking in All 24 Comparisons.}
NLL is scene-equal. Gain is shared minus \DQRDirect{} NLL;
NLL, gains, and intervals are in $10^{-3}$ nats/token; bold Holm $p<0.05$.}
\label{a:tab:native-sameinfo}
\begingroup
\setlength{\tabcolsep}{6pt}
\begin{tabular}{@{}lllrrrrr@{}}
\toprule
\multicolumn{3}{c}{Comparison} & \multicolumn{2}{c}{Reference-action NLL} &
\multicolumn{1}{c}{Reduction} &
\multicolumn{2}{c}{Statistical evidence}\\
\cmidrule(lr){1-3}\cmidrule(lr){4-5}\cmidrule(lr){6-6}\cmidrule(lr){7-8}
Model & Budget & Shared rule & Shared & \DQRTriplet{} & Gain $\uparrow$ & 95\% CI & Holm $p$\\
\midrule
NaVILA & B1 & \DQRShared{D} & 43.19 & 42.14 & 1.043 & [0.412, 1.727] & \textbf{0.01562}\\
 &  & \DQRShared{Q} & 72.35 & 42.14 & 30.204 & [13.936, 51.080] & \textbf{0.01562}\\
 &  & \DQRShared{R} & 65.88 & 42.14 & 23.735 & [14.374, 33.928] & \textbf{0.01562}\\
 &  & Equal fusion & 54.76 & 42.14 & 12.612 & [7.719, 18.454] & \textbf{0.01562}\\
\addlinespace
 & B2 & \DQRShared{D} & 45.14 & 43.08 & 2.065 & [0.920, 3.491] & \textbf{0.01562}\\
 &  & \DQRShared{Q} & 70.71 & 43.08 & 27.629 & [12.550, 44.564] & \textbf{0.01562}\\
 &  & \DQRShared{R} & 63.33 & 43.08 & 20.251 & [9.393, 32.542] & \textbf{0.01562}\\
 &  & Equal fusion & 54.43 & 43.08 & 11.354 & [5.420, 18.145] & \textbf{0.01562}\\
\midrule
StreamVLN & B1 & \DQRShared{D} & 73.37 & 67.43 & 5.936 & [1.916, 10.769] & 0.07031\\
 &  & \DQRShared{Q} & 151.45 & 67.43 & 84.016 & [41.961, 131.276] & \textbf{0.03125}\\
 &  & \DQRShared{R} & 165.08 & 67.43 & 97.647 & [52.394, 143.033] & \textbf{0.03125}\\
 &  & Equal fusion & 137.70 & 67.43 & 70.264 & [40.226, 102.130] & \textbf{0.03125}\\
\addlinespace
 & B2 & \DQRShared{D} & 85.50 & 76.04 & 9.462 & [1.913, 20.510] & 0.07031\\
 &  & \DQRShared{Q} & 154.01 & 76.04 & 77.972 & [32.129, 126.753] & 0.07031\\
 &  & \DQRShared{R} & 162.15 & 76.04 & 86.112 & [37.067, 137.016] & 0.07031\\
 &  & Equal fusion & 136.41 & 76.04 & 60.368 & [16.330, 108.384] & 0.07031\\
\midrule
NaVid & B1 & \DQRShared{D} & 62.13 & 58.20 & 3.931 & [1.981, 6.690] & \textbf{0.03125}\\
 &  & \DQRShared{Q} & 78.78 & 58.20 & 20.576 & [11.614, 32.925] & \textbf{0.03125}\\
 &  & \DQRShared{R} & 79.33 & 58.20 & 21.126 & [11.971, 33.588] & \textbf{0.03125}\\
 &  & Equal fusion & 71.89 & 58.20 & 13.687 & [6.765, 24.278] & \textbf{0.03125}\\
\addlinespace
 & B2 & \DQRShared{D} & 59.03 & 57.14 & 1.890 & [0.423, 3.116] & 0.07031\\
 &  & \DQRShared{Q} & 75.48 & 57.14 & 18.342 & [14.369, 23.283] & \textbf{0.03125}\\
 &  & \DQRShared{R} & 76.56 & 57.14 & 19.423 & [14.922, 25.654] & \textbf{0.03125}\\
 &  & Equal fusion & 69.45 & 57.14 & 12.310 & [8.756, 16.610] & \textbf{0.03125}\\
\bottomrule
\end{tabular}
\endgroup
\end{table*}

%% file: sec/score_comparison_statistics.tex
\begin{table*}[t]
\centering\small
\caption{\textbf{\DQRDirect{} Is below Every Adapted Score in All 30 Comparisons.}
Bold $p$ values mark the 25 comparisons that pass Holm correction.
Positive gain favors \DQRDirect{}. Gains and intervals are in $10^{-3}$
nats/token; states, operations, and bytes are matched.}
\label{a:tab:statsP2_scoreops}
\begingroup
\setlength{\tabcolsep}{7pt}
\begin{tabular}{@{}lllrrr@{}}
\toprule
\multicolumn{3}{c}{Comparison} &
\multicolumn{1}{c}{NLL reduction} &
\multicolumn{2}{c}{Statistical evidence}\\
\cmidrule(lr){1-3}\cmidrule(lr){4-4}\cmidrule(lr){5-6}
Model & Budget & Comparator & Gain $\uparrow$ & 95\% CI & Holm $p$\\
\midrule
NaVILA & B1 & VL-Cache & 13.773 & [9.630, 18.533] & \textbf{0.019531}\\
 &  & Ada-KV & 13.989 & [9.645, 19.081] & \textbf{0.019531}\\
 &  & MixKV & 14.416 & [10.390, 18.941] & \textbf{0.019531}\\
 &  & OBCache & 13.716 & [9.394, 18.790] & \textbf{0.019531}\\
 &  & Layer-DefensiveKV & 14.002 & [9.883, 18.836] & \textbf{0.019531}\\
\addlinespace
 & B2 & VL-Cache & 12.929 & [7.345, 18.904] & \textbf{0.019531}\\
 &  & Ada-KV & 13.135 & [7.538, 19.069] & \textbf{0.019531}\\
 &  & MixKV & 13.331 & [7.544, 19.398] & \textbf{0.019531}\\
 &  & OBCache & 13.205 & [7.395, 19.418] & \textbf{0.019531}\\
 &  & Layer-DefensiveKV & 13.271 & [7.516, 19.493] & \textbf{0.019531}\\
\midrule
StreamVLN & B1 & VL-Cache & 42.985 & [23.730, 63.678] & \textbf{0.039062}\\
 &  & Ada-KV & 42.891 & [23.169, 63.784] & \textbf{0.039062}\\
 &  & MixKV & 41.306 & [23.021, 60.898] & \textbf{0.039062}\\
 &  & OBCache & 42.696 & [24.216, 62.242] & \textbf{0.039062}\\
 &  & Layer-DefensiveKV & 43.511 & [24.378, 64.010] & \textbf{0.039062}\\
\addlinespace
 & B2 & VL-Cache & 33.497 & [9.674, 56.155] & 0.126953\\
 &  & Ada-KV & 33.273 & [8.919, 57.063] & 0.126953\\
 &  & MixKV & 32.679 & [9.133, 54.893] & 0.126953\\
 &  & OBCache & 33.169 & [8.667, 55.915] & 0.126953\\
 &  & Layer-DefensiveKV & 35.701 & [10.654, 59.513] & 0.126953\\
\midrule
NaVid & B1 & VL-Cache & 13.818 & [8.708, 20.913] & \textbf{0.039062}\\
 &  & Ada-KV & 12.450 & [9.171, 16.228] & \textbf{0.039062}\\
 &  & MixKV & 11.777 & [9.003, 14.938] & \textbf{0.039062}\\
 &  & OBCache & 12.016 & [8.803, 15.543] & \textbf{0.039062}\\
 &  & Layer-DefensiveKV & 12.037 & [9.076, 15.341] & \textbf{0.039062}\\
\addlinespace
 & B2 & VL-Cache & 12.482 & [9.260, 15.543] & \textbf{0.039062}\\
 &  & Ada-KV & 11.248 & [8.592, 13.964] & \textbf{0.039062}\\
 &  & MixKV & 14.136 & [10.036, 18.820] & \textbf{0.039062}\\
 &  & OBCache & 12.851 & [10.002, 15.525] & \textbf{0.039062}\\
 &  & Layer-DefensiveKV & 12.754 & [9.629, 15.658] & \textbf{0.039062}\\
\bottomrule
\end{tabular}
\endgroup
\end{table*}

%% file: sec/C_online_details.tex
\section{Online Implementation and Closed-Loop Evaluation}
\label{a:sec:closedloop}
This appendix supports the online method in
Sections~\ref{m:sec:keep} and~\ref{m:sec:store} and the closed-loop
results in Sections~\ref{m:sec:results} and~\ref{m:sec:cost}. It
describes cache integration,
the exact evaluation of precision changes, byte accounting, the
evaluation protocol and statistics, complete results, storage and
runtime measurements, and an episode-length analysis.

\subsection{Cache Integration and Quantization}
The adapters separate compressible visual positions from protected
instruction and text positions, retain the original logical position
indices, and follow each framework's cache update interface. NaVid and
NaVILA rebuild their visual prompts; StreamVLN reuses a streaming
context. NaVILA and StreamVLN use the same allocator, extended to
grouped-query attention. NaVILA compresses each decision's visual KV
once, during its first decoding forward. StreamVLN compresses the visual
rows added by each prefill once, at that turn's first decoding forward;
earlier compressed segments stay fixed in the cache and still receive
attention until the official 32-step window reset. Every other setting
is shared by the three frameworks and both datasets
(Table~\ref{a:tab:config}). The detailed execution below is for NaVid.

\begin{table}[t]
\centering\small
\caption{\textbf{One Configuration for All Frameworks and Datasets.}
Settings of \Ours in every closed-loop condition; only the visual-KV
cap differs between frameworks, and no setting differs between
datasets.}
\label{a:tab:config}
\renewcommand{\arraystretch}{1.12}
\setlength{\tabcolsep}{4pt}
\begin{tabular}{@{}>{\raggedright\arraybackslash}p{68pt}>{\raggedright\arraybackslash}p{\dimexpr\linewidth-76pt\relax}@{}}
\toprule
Component & Setting\\
\midrule
Retention & head-mean attention of the first decoding query\\
Retention quota & $m=3$ times the cap at FP16 cost\\
Precision tiers & INT4, INT8, FP16\\
Quantizer & per-channel keys over 32-position blocks; per-position values\\
Probe queries & last three prompt queries and first decoding query,
weights $(1/12,1/12,1/12,3/4)$\\
Exchange search & $4\times4$ candidate pairs per tier boundary, at most
four rounds\\
Guard & no probe error above the initial layout\\
Visual-KV cap & NaVid: 8\,MiB in total; NaVILA, StreamVLN: 1/18 of
each layer's native 16-bit bytes\\
\midrule
Training, labels & none; no extra forward pass\\
\bottomrule
\end{tabular}
\end{table}

NaVid uses the released 7B R2R+RxR checkpoint and official code at
commit \texttt{ce2f804}. It encodes each past RGB frame into four visual
tokens and the current frame into 64. The full visual prefill is
unchanged. After a
layer computes the first decoding query's attention output, its visual
positions are scored by head-mean attention and the compressed cache is
stored for subsequent decoding forwards. The procedure restarts at the
next action request. The source checkpoint is
\begin{quote}\scriptsize\ttfamily
navid-7b-full-224-video-fps-1-grid-2-\\*
r2r-rxr-training-split
\end{quote}

Retained visual positions are compacted in their original order, with
logical and rotary positions preserved. Quantizer blocks contain only
retained visual positions. Keys use per-channel ranges over blocks of
32 positions and values use per-position ranges. Ranges are fixed by
the data and do not change with bit width. INT4/INT8 candidates use the
actual rounded and reconstructed values; FP16 candidates use source
values. Text and special positions stay at native precision.

\subsection{Exact Evaluation of Precision Changes}
\label{a:sec:closedloop-procedure}
For retained visual positions $S$ and protected text positions $P$,
let $q_{hj}$ be probe query $j$ in head $h$, with dimension $d$.
The deployed quantizer's reconstructed keys and values give
\begin{equation}
 o_{hj}(b)=\frac{\sum_{i\in P\cup S}
  \exp\!\big(q_{hj}^{\top}\hat k_{hi}^{(b_i)}/\sqrt d\big)\,
  \hat v_{hi}^{(b_i)}}
 {\sum_{i\in P\cup S}
  \exp\!\big(q_{hj}^{\top}\hat k_{hi}^{(b_i)}/\sqrt d\big)}.
 \label{m:eq:online-output}
\end{equation}
For text positions, $b_i=16$ in NaVid. Causal masking applies. The
reference $o^{*}_{hj}$ in Eq.~\eqref{m:eq:online-objective} evaluates
this expression over $P\cup V$ with the FP16 source keys and values;
with $S$ fixed, the loss varies only through precision. Candidate
exchanges are evaluated against the current assignment because their
errors can interact and need not decrease monotonically as bit width grows.

For query $j$, head $h$, position $i$, and precision $b$, precompute the
contributions
\begin{align}
 z_{hij}(b)&=\exp(q_{hj}^{\top}\hat k_{hi}^{(b)}/\sqrt d-m_{hj}),\\
 n_{hij}(b)&=z_{hij}(b)\hat v_{hi}^{(b)},
\end{align}
where $m_{hj}$ is a shared numerical stabilization constant and causal
masking is applied. Summing these contributions gives the numerator $N$
and denominator $Z$ of Eq.~\eqref{m:eq:online-output}. For a change to
positions in $A$, update
\begin{align}
 N'&=N+\sum_{i\in A}[n_i(b_i')-n_i(b_i)],\\
 Z'&=Z+\sum_{i\in A}[z_i(b_i')-z_i(b_i)].
\end{align}
The output $N'/Z'$ and reconstruction loss are exact for these fixed
queries and representations, including the joint attention changes.
The probes are the last three prompt queries and the first decoding
query, with fixed weights $(1/12,1/12,1/12,3/4)$. Each query's error
is normalized by its reference output energy summed over heads.
These updates require no additional full-model forward pass.

Algorithm~\ref{m:alg:ours} gives the complete allocation. The multiplier
$m=3$, the four-position candidate lists, and the four-round limit are
fixed before evaluation. Byte costs include the key metadata of each
block holding a low-bit entry, so INT8/FP16 exchanges can change the
cost. Eq.~\eqref{m:eq:exchange-guard} is checked on FP32 losses with
tolerances of $10^{-10}$ (loss decrease) and $10^{-9}$ (each probe);
ties in $L$ go to the smaller cost. After packing, the FP16 source,
probe queries, and temporary scoring contributions are released.

\begin{algorithm}[t]
\caption{\Ours: retention and precision under a layer byte budget}
\label{m:alg:ours}
\begin{algorithmic}[1]
\Require visual positions $V$ with head-mean attention scores $s_i$ of
the first decoding query; protected positions $P$; cap $B$; ledger
$c(\cdot)$; multiplier $m=3$; probe queries with weights $w$
\State $S\gets$ highest-$s$ positions of $V$ that fit $mB$ at FP16 cost
\Comment{keep}
\State shorten $S$ in $s$ order until all-INT4 storage fits $B$
\State compute FP16 reference outputs $o^{*}$ over $P\cup V$
\State precompute each $i\in S$'s numerator and normalizer terms at
INT4, INT8, FP16
\State $b\gets$ FP16 on $S$\Comment{initial layout}
\If{$c(b)>B$}
  \State $b\gets$ INT8 on $S$; demote positions to INT4 in increasing
  $s$ until $c(b)\le B$
  \State raise positions in decreasing $s$ to FP16, else INT8, while
  $c(b)\le B$ (two passes)
\EndIf
\State $b^{0}\gets b$
\For{at most four rounds}\Comment{exchange}
  \State pair the four highest-$s$ positions of each lower tier with the
  four lowest-$s$ positions of the next tier up
  \State stop if no pair satisfies Eq.~\eqref{m:eq:exchange-guard};
  otherwise apply the one with the lowest $L$
\EndFor
\State pack $S$ with tiers $b$, verify the bytes, release the FP16 source
\end{algorithmic}
\end{algorithm}

\subsection{Physical Byte Accounting}
For NaVid's 32 heads of dimension 128, one retained position costs
4,240 bytes per layer at INT4, 8,336 at INT8, and 16,396 at FP16 in the
packed mixed-precision layout. These include codes or payloads, value
metadata, 32-bit indices, and an 8-byte logical identifier. Every block
with any low-bit entry adds 16,384 bytes of key metadata; code buffers
are aligned to 16 bytes. The initial retention quota uses an FP16 cost
of 16,392 bytes per position before the mixed-format index is added.

At an 8\,MiB total cap, each layer receives 262,144 bytes. The fixed
multiplier $m=3$ selects $\lfloor786432/16392\rfloor=47$ positions.
All-INT4 storage costs 232,048 bytes and fits, so the selected set is
not shortened. From all-INT8 storage (424,560 bytes), moving the 40
lowest-scoring positions to INT4 reaches 260,720 bytes; the remaining
1,424 bytes allow no upgrade, and exchanges keep these counts. Every
saved NaVid decision therefore stores 47 positions per layer, seven at
INT8 and 40 at INT4 (8,343,040 bytes or 7.96\,MiB over 32 layers). These are storage costs, distinct from
temporary prefill and scoring allocations.

\begin{table}[H]
\centering\small
\caption{\textbf{How the Retained Cache Fits the Layer Budget.}
Physical bytes per layer in the saved 8\,MiB NaVid evaluations.}
\label{a:tab:closedloop-ledger}
\renewcommand{\arraystretch}{1.16}
\setlength{\tabcolsep}{3pt}
\begin{tabular}{p{\dimexpr\linewidth-126pt\relax}>{\raggedleft\arraybackslash}p{59pt}>{\raggedleft\arraybackslash}p{49pt}}
\toprule
Layout & Positions & Bytes\\
\midrule
All INT4, retained set & 47 & 232,048\\
All FP16, retained set & 47 & 770,612\\
\rowcolor{TableOurs}
\Ours, 7 INT8 and 40 INT4 & 47 & \textbf{260,720}\\
\midrule
All native positions at INT4 & 287.4 (mean) & $\approx1.37$M\\
\bottomrule
\end{tabular}
\end{table}
Table~\ref{a:tab:closedloop-ledger} shows why both operations are needed:
the retained set exceeds the cap at FP16, while retaining all native
positions would exceed it even at INT4. The last row is a storage-cost
reference, not an evaluated configuration.

\setcounter{dbltopnumber}{3}
\renewcommand{\dbltopfraction}{0.9}
\begin{table*}[tp]
\centering\small
\caption{\textbf{SR Retention under Two Resampling Models.}
Ret.\ is \Ours SR as a percentage of native SR, with paired
percentile-bootstrap 95\% intervals over episodes or scenes; $p$ is the
two-sided exact McNemar test, and Holm adjusts over the six SR tests.}
\label{a:tab:closedloop-retention}
\setlength{\tabcolsep}{7pt}
\begin{tabular}{@{}llrrrccrr@{}}
\toprule
& & & Successes & & \multicolumn{2}{c}{95\% CI of Ret.} & & \\
\cmidrule(lr){6-7}
Framework & Dataset & Episodes & Native\,/\,\Ours{} & Ret.\ (\%) & Episode & Scene & $p$ & Holm $p$\\
\midrule
NaVid & R2R-CE & 1,839 & 762 / 729 & 95.67 & [90.47, 101.22] & [92.50, 98.86] & 0.137 & 0.821\\
 & RxR-CE & 1,223 & 586 / 593 & 101.19 & [96.31, 106.67] & [97.87, 104.36] & 0.696 & 1.000\\
NaVILA & R2R-CE & 1,839 & 993 / 991 & 99.80 & [97.15, 102.52] & [97.86, 102.23] & 0.942 & 1.000\\
 & RxR-CE & 1,223 & 661 / 674 & 101.97 & [98.53, 105.50] & [98.65, 105.37] & 0.294 & 1.000\\
StreamVLN & R2R-CE & 1,839 & 1,055 / 1,024 & 97.06 & [93.11, 101.07] & [91.97, 103.25] & 0.161 & 0.821\\
 & RxR-CE & 1,223 & 725 / 705 & 97.24 & [92.44, 102.31] & [91.68, 102.09] & 0.306 & 1.000\\
\bottomrule
\end{tabular}
\end{table*}

\input{sec/table4_paired}

\begin{table*}[tp]
\centering\small
\caption{\textbf{Paired NE and nDTW Differences.}
\Ours{} minus native; NE in meters, nDTW in percentage points; intervals
as in Table~\ref{a:tab:closedloop-retention}.}
\label{a:tab:closedloop-diffs}
\setlength{\tabcolsep}{7pt}
\begin{tabular}{@{}llrccrcc@{}}
\toprule
& & \multicolumn{3}{c}{NE (m)} & \multicolumn{3}{c}{nDTW (points)}\\
\cmidrule(lr){3-5}\cmidrule(l){6-8}
Framework & Dataset & $\Delta$ & Episode CI & Scene CI & $\Delta$ & Episode CI & Scene CI\\
\midrule
NaVid & R2R-CE & $+0.12$ & [$-0.10$, $+0.33$] & [$-0.07$, $+0.30$] & $-1.23$ & [$-2.38$, $-0.05$] & [$-1.91$, $-0.64$]\\
 & RxR-CE & $-0.35$ & [$-0.76$, $+0.04$] & [$-0.62$, $-0.11$] & $+1.03$ & [$-0.34$, $+2.43$] & [$-0.21$, $+2.10$]\\
NaVILA & R2R-CE & $+0.00$ & [$-0.18$, $+0.18$] & [$-0.12$, $+0.13$] & $-0.34$ & [$-1.15$, $+0.46$] & [$-1.36$, $+0.64$]\\
 & RxR-CE & $+0.02$ & [$-0.26$, $+0.33$] & [$-0.20$, $+0.31$] & $+0.01$ & [$-1.01$, $+1.01$] & [$-1.26$, $+1.14$]\\
StreamVLN & R2R-CE & $+0.10$ & [$-0.16$, $+0.36$] & [$-0.22$, $+0.42$] & $-1.73$ & [$-3.09$, $-0.36$] & [$-3.67$, $+0.16$]\\
 & RxR-CE & $+0.15$ & [$-0.29$, $+0.59$] & [$-0.46$, $+0.76$] & $-2.20$ & [$-3.96$, $-0.44$] & [$-3.99$, $-0.29$]\\
\bottomrule
\end{tabular}
\end{table*}

\begin{table*}[tp]
\centering\small
\caption{\textbf{Oracle Success and Path Fidelity.}
OSR, nDTW, and sDTW in percent.}
\label{a:tab:closedloop-trajectory}
\setlength{\tabcolsep}{8pt}
\begin{tabular}{@{}llrrrrrr@{}}
\toprule
& & \multicolumn{2}{c}{OSR $\uparrow$} & \multicolumn{2}{c}{nDTW $\uparrow$} &
\multicolumn{2}{c}{sDTW $\uparrow$}\\
\cmidrule(lr){3-4}\cmidrule(lr){5-6}\cmidrule(l){7-8}
Framework & Dataset & Native & \Ours{} & Native & \Ours{} & Native & \Ours{}\\
\midrule
NaVid & R2R-CE & 48.89 & 47.09 & 58.56 & 57.33 & 34.88 & 32.91\\
 & RxR-CE & 56.58 & 57.65 & 53.73 & 54.76 & 38.21 & 38.73\\
NaVILA & R2R-CE & 61.61 & 61.23 & 64.03 & 63.69 & 46.86 & 46.72\\
 & RxR-CE & 64.02 & 65.17 & 62.54 & 62.55 & 45.81 & 46.53\\
StreamVLN & R2R-CE & 64.71 & 64.22 & 65.23 & 63.49 & 49.68 & 47.48\\
 & RxR-CE & 68.36 & 67.21 & 65.19 & 63.00 & 49.59 & 47.50\\
\bottomrule
\end{tabular}
\end{table*}

\begin{table*}[tp]
\centering\small
\caption{\textbf{Local Native Runs beside Published Results.}
SR and SPL in percent, NE in meters. Published values are from the
original papers; local values are our uncompressed runs on the evaluated
episodes. Local RxR-CE rows use only the 1,223 en-US episodes. Retention
in Table~\ref{m:tab:frameworks} uses the local runs.}
\label{a:tab:published}
\setlength{\tabcolsep}{8pt}
\begin{tabular}{@{}llrrrrrr@{}}
\toprule
& & \multicolumn{3}{c}{Published} & \multicolumn{3}{c}{Local native}\\
\cmidrule(lr){3-5}\cmidrule(l){6-8}
Framework & Dataset & SR & SPL & NE & SR & SPL & NE\\
\midrule
NaVid \cite{zhang2024navid} & R2R-CE & 37.4 & 35.9 & 5.47 & 41.44 & 36.39 & 5.67\\
 & RxR-CE & 23.8 & 21.2 & 8.41 & 47.91 & 38.23 & 7.25\\
NaVILA \cite{cheng2025navila} & R2R-CE & 54.0 & 49.0 & 5.22 & 54.00 & 49.47 & 5.21\\
 & RxR-CE & 49.3 & 44.0 & 6.77 & 54.05 & 47.00 & 5.96\\
StreamVLN \cite{wei2025streamvln} & R2R-CE & 56.9 & 51.9 & 4.98 & 57.37 & 51.23 & 4.78\\
 & RxR-CE & 52.9 & 46.0 & 6.22 & 59.28 & 49.15 & 5.36\\
\bottomrule
\end{tabular}
\end{table*}

\begin{table*}[tp]
\centering\small
\caption{\textbf{Stored Visual KV, Time, and Peak Memory per Prediction Call.}
Means per prediction call from the adopted episode records; Peak is the
largest PyTorch peak allocation over episodes. For NaVILA and
StreamVLN, uncompressed visual KV is computed on \Ours's own calls.
$^\dagger$For NaVid,
it is the native run's own mean, and the ratio compares the two runs.
Hardware differs across frameworks, so timings compare the two arms of
one framework only.}
\label{a:tab:closedloop-telemetry}
\setlength{\tabcolsep}{5pt}
\begin{tabular}{@{}llrrrrrrrrr@{}}
\toprule
& & \multicolumn{3}{c}{Visual KV per call (MiB)} &
\multicolumn{2}{c}{Time per call (s)} &
\multicolumn{2}{c}{Peak (GiB)} &
\multicolumn{2}{c}{Prediction calls}\\
\cmidrule(lr){3-5}\cmidrule(lr){6-7}\cmidrule(lr){8-9}\cmidrule(l){10-11}
Framework & Dataset & Uncompr. & \Ours{} & Ratio & Native & \Ours{} & Native & \Ours{} & Native & \Ours{}\\
\midrule
NaVid & R2R-CE & 143.72\rlap{$^\dagger$} & 7.96 & 18.06\rlap{$^\dagger$} & 1.108 & 2.196 & 17.95 & 17.95 & 60,695 & 60,293\\
 & RxR-CE & 295.81\rlap{$^\dagger$} & 7.96 & 37.18\rlap{$^\dagger$} & 2.140 & 3.169 & 18.97 & 18.79 & 104,813 & 103,002\\
NaVILA & R2R-CE & 196.00 & 10.88 & 18.01 & 0.666 & 2.019 & 17.54 & 17.54 & 96,099 & 95,725\\
 & RxR-CE & 196.00 & 10.88 & 18.01 & 0.693 & 2.101 & 17.92 & 17.92 & 90,235 & 88,062\\
StreamVLN & R2R-CE & 101.25 & 5.59 & 18.11 & 0.271 & 1.317 & 17.56 & 16.24 & 39,465 & 41,806\\
 & RxR-CE & 111.31 & 6.15 & 18.10 & 0.278 & 1.327 & 18.09 & 16.72 & 36,064 & 39,100\\
\bottomrule
\end{tabular}
\end{table*}

\subsection{Evaluation Protocol}
\label{a:sec:closedloop-protocol}
\paragraph{Cohorts and Metrics.}
Every condition evaluates either the 1,839 R2R-CE val-unseen episodes or
the 1,223 en-US guide episodes of RxR-CE val-unseen, each set covering 11
scenes, with the official success criterion (stopping within 3\,m) and
SPL. Both arms of a condition use the same episode IDs, giving 18,372
episode executions in 9,186 pairs. All runners look up reference paths
by episode ID, and every RxR-CE row uses the 1,223 en-US episodes with
finite NE and SPL; no episode is dropped or imputed. Means weight
episodes equally.
Success retention is
$100\,\mathrm{SR}_{\Ours}/\mathrm{SR}_{\mathrm{native}}$ against the
local native run of the same framework and dataset. Visual-KV
compression counts packed codes, quantizer metadata, and position
identifiers; text remains at native precision.

\paragraph{Checkpoints.}
NaVid uses the checkpoint given above. NaVILA uses
\texttt{a8cheng/navila-llama3-8b-8f} (FP16 Llama-3-8B, 32 layers, 32
query and 8 key--value heads). StreamVLN uses the released checkpoint
below at revision \texttt{f1f76c6} (BF16 Qwen2-7B, 28 layers, 28 query
and 4 key--value heads):
\begin{quote}\scriptsize\ttfamily
mengwei0427/StreamVLN\_Video\_qwen\_1\_5\_\\*
r2r\_rxr\_envdrop\_scalevln\_v1\_3
\end{quote}
Each framework uses its own checkpoint, training mixture, and decoding
implementation.

\paragraph{Execution and Operating Points.}
NaVILA and StreamVLN follow one frozen plan. Python, NumPy, PyTorch, and
CUDA are seeded with 42 at every episode start in both arms, episodes
stop after at most 500 primitive steps, and each benchmark is split into
24 shards. Both arms of a shard run on the same host and physical
GPU with the same software (NaVILA: PyTorch~2.3.1,
Transformers~4.37.2, SDPA attention, greedy decoding; StreamVLN:
PyTorch~2.1.2, Transformers~4.45.1, FlashAttention-2). NaVid keeps its
archived evaluation, with temperature 0.2 and the same
prompt, sensors, parser, action queue, and official evaluator in both
arms. On R2R-CE (\texttt{R2R\_VLNCE\_v1-3\_preprocessed}), a seed-42
permutation with scene collation divides the episodes into 24 shards,
15 of 77 episodes and nine of 76, each seeded with 42; on RxR-CE, every
episode starts from seed 42 and stops after at most 500 steps.
Each framework uses one fixed operating point across both datasets, as
given in Section~\ref{m:sec:closedloop-protocol} and
Table~\ref{a:tab:config}.

\subsection{Statistical Analysis}
\label{a:sec:closedloop-stats}
All contrasts pair native and \Ours by framework, dataset, and episode
ID; differences are \Ours{} minus native. SR uses the two-sided exact
McNemar test, with a Holm adjustment over the six SR tests.
Confidence intervals are paired percentile-bootstrap 95\% intervals with
10,000 resamples (seed 20261106) that resample either episodes or the
eleven scenes of a benchmark. We report both models for every contrast.

The eviction-only run of Section~\ref{m:sec:results} belongs to the same
archived NaVid evaluation as the native run: it uses the same 1,839
episode IDs, shards, seeds, checkpoint, and 8\,MiB cap as \Ours, and
differs only in the compression rule. It succeeds on 700 episodes, against 729
for \Ours and 762 for the native run. Paired by episode, \Ours alone
succeeds on 248 episodes and the eviction-only run alone on 219, an SR
difference of 1.58 points in favor of \Ours, with exact McNemar $p=0.20$.

\subsection{Complete Closed-Loop Results}
\label{a:sec:closedloop-results}
\begin{figure}[t]
\centering
\includegraphics[width=\linewidth]{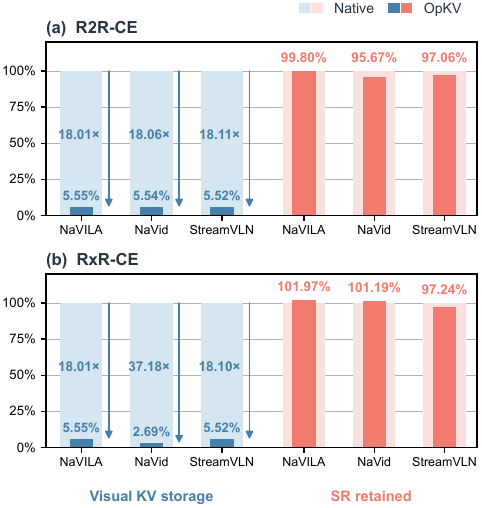}
\caption{\textbf{SR Is Well Maintained at a Nominal Visual-KV Compression
of About 18$\times$.}
Visual-KV storage and navigation-success retention on (a) R2R-CE and
(b) RxR-CE. Pale bars denote the local uncompressed reference (100\%),
and dark bars show \Ours. Blue bars report remaining visual-KV storage,
with arrows labeled by the compression ratio; coral bars report SR
retention relative to the native run.}
\label{m:fig:storage-sr}
\end{figure}
In all six conditions, \Ours retains more than 95\% of native SR at the
storage reductions shown in Figure~\ref{m:fig:storage-sr} and
Table~\ref{m:tab:frameworks}, and it exceeds native SR on RxR-CE for
NaVid and NaVILA. Table~\ref{a:tab:closedloop-retention} gives SR
retention with intervals under both resampling models. The
episode-paired SR and SPL differences appear in Table~\ref{m:tab:paired};
SPL changes share the sign of the SR change in every condition. Paired NE and nDTW differences are in
Table~\ref{a:tab:closedloop-diffs}, and OSR, nDTW, and sDTW in
Table~\ref{a:tab:closedloop-trajectory}; path fidelity stays within
2.2 points of native everywhere and improves on NaVid RxR-CE.
Table~\ref{a:tab:published} shows that the references are strong: on
R2R-CE the local native runs match or exceed the published SR of all
three frameworks, and on RxR-CE they exceed it for all three.

\subsection{Storage and Runtime}
\label{a:sec:closedloop-runtime}
\begin{table*}[tp]
\centering\small
\caption{\textbf{NaVid's SR Difference Grows with Reference-Path Length.}
Paired SR difference, \Ours{} minus native, in percentage points, for
thirds of each condition's episodes ordered by reference-path length.
Parentheses give the episodes that only \Ours completes and those that
only native completes. Trend is the least-squares slope in points per
standard deviation of path length within the condition, and $p$ is its
two-sided permutation $p$ (10,000 permutations).}
\label{a:tab:closedloop-length}
\setlength{\tabcolsep}{6pt}
\begin{tabular}{@{}llrrrrr@{}}
\toprule
Framework & Dataset & Shortest third & Middle third & Longest third & Trend & $p$\\
\midrule
NaVid & R2R-CE & $-3.92$ (74/98) & $-2.78$ (68/85) & $+1.30$ (73/65) & $+2.86$ & 0.013\\
 & RxR-CE & $-1.23$ (18/23) & $-1.72$ (43/50) & $+4.66$ (60/41) & $+2.39$ & 0.053\\
NaVILA & R2R-CE & $-1.31$ (24/32) & $+1.14$ (37/30) & $-0.16$ (33/34) & $+0.46$ & 0.530\\
 & RxR-CE & $-0.25$ (14/15) & $+5.39$ (34/12) & $-1.96$ (24/32) & $-0.01$ & 0.988\\
StreamVLN & R2R-CE & $-5.39$ (62/95) & $+1.80$ (76/65) & $-1.46$ (76/85) & $+1.18$ & 0.308\\
 & RxR-CE & $+0.74$ (41/38) & $-2.70$ (57/68) & $-2.94$ (64/76) & $-2.06$ & 0.178\\
\bottomrule
\end{tabular}
\end{table*}
Table~\ref{a:tab:closedloop-telemetry} separates stored visual KV from
the cost of a complete prediction call. On the same calls, \Ours stores
18.0--18.1$\times$ less visual KV than the uncompressed cache on NaVILA
and StreamVLN; NaVid's fixed 7.96\,MiB is 18.1$\times$ below its native
mean on R2R-CE and 37.2$\times$ below it on RxR-CE, whose longer
episodes grow the native cache. The byte audits report no cap
violations: NaVid stores 8,343,040 visual bytes per decision under its
8,388,608-byte cap, and no NaVILA or StreamVLN layer exceeds its 1/18
cap. Peak allocation is unchanged on NaVILA and NaVid R2R-CE and falls by
0.18\,GiB on NaVid RxR-CE and by 1.32--1.37\,GiB on StreamVLN; it includes the weights, the
full-precision prefill, protected text, and temporary buffers, so it
does not shrink in proportion to the visual cache. Each arm follows its
own trajectories, so call counts differ. In our implementation,
quantization and allocation add 1.0--1.4\,s per prediction call, for
example 0.271 versus 1.317\,s on StreamVLN's R2R-CE episodes; with
StreamVLN's cross-step reuse, each visual segment is compressed once and
its savings persist over later steps.

\subsection{Episode-Length Analysis}
\label{a:sec:closedloop-length}
\begin{figure}[t]
\centering
\includegraphics[width=\linewidth]{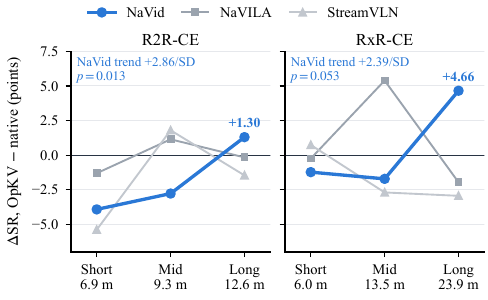}
\caption{\textbf{\Ours's Gain on NaVid Grows with Path Length.}
Paired SR difference, \Ours{} minus native, in thirds of each
condition's episodes ordered by reference-path length; tick labels give
the mean path length of each third. Trend: least-squares slope in
points per standard deviation of path length, with its permutation
$p$.}
\label{a:fig:length}
\end{figure}

Section~\ref{m:sec:results} relates the paired SR differences to episode
length. Each episode's features come from the val-unseen episode files,
so neither run influences them: the reference-path length, summed over
consecutive reference waypoints; the number of ground-truth reference
actions; and the number of instruction words. Within each condition,
episodes are split into thirds at the 1/3 and 2/3 order statistics of
path length, 8.24 and 10.37\,m on R2R-CE and 9.81 and 17.49\,m on
RxR-CE; episodes tied at a cut go to the upper third, and the three
frameworks share each dataset's episodes and cut points.
Table~\ref{a:tab:closedloop-length} and Figure~\ref{a:fig:length} give
the SR difference in each third. Longer episodes are harder for every
framework: native SR falls from the shortest to the longest third in
all six conditions, for NaVid on R2R-CE from 52.1\% to 32.0\%. On
exactly these hardest episodes, \Ours overtakes native NaVid, by 1.30
points on R2R-CE and 4.66 points on RxR-CE, where it completes 60
episodes that native fails against 41 in the other direction.

Each trend is the least-squares slope of the per-episode SR difference,
in points, on the feature standardized within its dataset, with both
variables centered within each dataset. Two-sided permutation $p$ values
shuffle the differences within the same strata (10,000 permutations,
seed 20261106), which keeps each dataset's wins, losses, and ties.
Pooled over both datasets, NaVid's SR difference grows by 2.67 points
per standard deviation of path length ($p=0.002$) and by 2.39 points
per standard deviation of reference actions ($p=0.005$); both remain
below 0.05 after Holm correction over the nine tests that pair each
framework with each feature. The pooled path-length slopes of NaVILA and
StreamVLN are $+0.27$ ($p=0.64$) and $-0.11$ ($p=0.90$), and NaVid's
slope exceeds their joint slope by 2.59 points ($p=0.009$). For the difficulty control, an
episode's difficulty is the fraction of the other two frameworks whose
native run fails it (0, 1/2, or 1); centering and permutation then use
strata defined by dataset and difficulty, which leaves NaVid slopes of
2.44 for path length ($p=0.007$) and 2.08 for reference actions
($p=0.021$). Fitting path length and instruction words jointly gives
NaVid slopes of $+3.10$ and $-1.02$ points per standard deviation.

Weighted by prediction calls as in
Table~\ref{a:tab:closedloop-telemetry}, NaVid's native run stores 210.8,
272.4, and 337.1\,MiB of visual KV per call in the three RxR-CE thirds
and 121.6, 130.9, and 169.7\,MiB in the three R2R-CE thirds, against
7.96\,MiB for \Ours.
NaVILA stores 196.0\,MiB natively in every third. StreamVLN's
uncompressed visual KV on \Ours's calls grows from 92.2 to 118.3\,MiB
across the RxR-CE thirds, but its per-layer cap keeps the reduction near
18$\times$.

\paragraph{Effect of Deleting Stale Entries.}
With $\varepsilon=\sum_{i\in\mathcal E}p_i$, the output splits into
$o=(1-\varepsilon)\,o_{-\mathcal E}+\varepsilon\,\bar v_{\mathcal E}$,
where $o_{-\mathcal E}$ renormalizes attention over the retained
positions; rearranging gives Eq.~\eqref{m:eq:delete-set}. For a
differentiable margin $m$,
\[
\begin{aligned}
 m(o_{-\mathcal E})-m(o)&=\varepsilon\,(\nabla_o m)^{\top}
 (o_{-\mathcal E}-\bar v_{\mathcal E})\\
 &\quad+O\bigl(\varepsilon^2\|o_{-\mathcal E}-\bar v_{\mathcal E}\|^2\bigr).
\end{aligned}
\]
Because $p_i=a_i/\sum_j a_j$, the deleted mass is
$\sum_{i\in\mathcal E}a_i/(A+\sum_{i\in\mathcal E}a_i)$, which equals
Eq.~\eqref{m:eq:stale-mass} when $\mathcal E$ holds $n$ entries with
mean $\bar a$; its derivative in $n$, $A\bar a/(A+n\bar a)^2$, is
positive. The argument concerns one head and one query and linearizes
the margin. It shows how deletion can raise a margin and why the effect
grows with the number of stale entries.

%% file: sec/table4_paired.tex
\begin{table*}[tp]
\centering\small
\caption{\textbf{Paired Navigation Differences and Uncertainty.}
Paired differences, \Ours{} minus native, in percentage points over the
same episodes. W\,/\,L\,/\,T counts episodes that only \Ours completes,
that only native completes, and on which both agree. Intervals are
paired percentile-bootstrap 95\% intervals that resample episodes or the
eleven scenes of each benchmark (10,000 resamples); $p$ is the
two-sided exact McNemar test for SR.}
\label{m:tab:paired}
\setlength{\tabcolsep}{3.5pt}
\begin{tabular}{@{}llrrccrrcc@{}}
\toprule
& & & \multicolumn{4}{c}{SR} & \multicolumn{3}{c}{SPL}\\
\cmidrule(lr){4-7}\cmidrule(l){8-10}
Framework & Dataset & W\,/\,L\,/\,T & $\Delta$ & Episode CI & Scene CI & $p$ &
$\Delta$ & Episode CI & Scene CI\\
\midrule
NaVid & R2R-CE & 215 / 248 / 1376 & $-1.79$ & [$-4.02$, $+0.49$] & [$-3.01$, $-0.49$] & 0.137 & $-2.07$ & [$-4.00$, $-0.08$] & [$-3.37$, $-0.66$]\\
 & RxR-CE & 121 / 114 / 988 & $+0.57$ & [$-1.80$, $+3.11$] & [$-1.10$, $+1.95$] & 0.696 & $+0.11$ & [$-1.68$, $+1.97$] & [$-1.55$, $+1.50$]\\
NaVILA & R2R-CE & 94 / 96 / 1649 & $-0.11$ & [$-1.58$, $+1.36$] & [$-1.18$, $+1.14$] & 0.942 & $-0.07$ & [$-1.30$, $+1.15$] & [$-1.17$, $+1.19$]\\
 & RxR-CE & 72 / 59 / 1092 & $+1.06$ & [$-0.82$, $+2.94$] & [$-0.75$, $+2.87$] & 0.294 & $+1.01$ & [$-0.42$, $+2.41$] & [$-0.15$, $+2.27$]\\
StreamVLN & R2R-CE & 214 / 245 / 1380 & $-1.69$ & [$-4.02$, $+0.60$] & [$-4.90$, $+1.75$] & 0.161 & $-1.65$ & [$-3.72$, $+0.40$] & [$-4.78$, $+1.54$]\\
 & RxR-CE & 162 / 182 / 879 & $-1.64$ & [$-4.58$, $+1.31$] & [$-5.05$, $+1.21$] & 0.306 & $-2.14$ & [$-4.65$, $+0.35$] & [$-5.06$, $+0.54$]\\
\bottomrule
\end{tabular}
\end{table*}

%% file: sec/D_ranking_recovery.tex
\Needspace{130pt}
\section{Pre-Generation Scores Do Not Replace Measured Rankings}
\label{m:app:online}
The offline oracle uses intervention responses that are unavailable at
inference time. We test whether 47 scores available before action
generation can recover the measured \DQRBadge{D}/\DQRBadge{Q}/\DQRBadge{R}
rankings, and whether rankings
predicted from them allocate as well as measured ones. Both tests show
that they do not, which motivates \Ours's design: instead of predicting
an operation's effect from fixed scores, it evaluates each precision
change directly with queries the model has already computed
(Appendix~\ref{a:sec:closedloop-procedure}).

\subsection{Inputs and Fitting Protocol}
For each NaVILA cache group, 47 scores cover attention summaries,
value-weighted saliency, quantization residuals, local attention-output
changes, and frame diversity. The panel includes adapted signals from
VL-Cache, Ada-KV, MixKV, OBCache, and Layer-DefensiveKV, with 12 matched
readouts at instruction queries. Scores exclude reference-action tokens
and response labels.

Inputs are percentile ranks over each state's 64 groups, standardized
using the fitting data. Three linear functions with signed coefficients
predict \DQRBadge{D}, \DQRBadge{Q}, and \DQRBadge{R}. A regularized logistic ranking loss orders non-tied
group pairs within each layer block, weighting states and eligible
blocks equally. The regularization strength is selected from
$\{0.01,0.1,1\}$ inside the fitting folds.

A metadata-only hash fixes eight fitting states from four scenes and
eight evaluation states from four other scenes. Nested scene-held-out
evaluation withholds one fitting scene at a time and chooses
regularization on the remaining scenes. A final fit on all eight
fitting states is frozen before evaluation. The eight evaluation states
also served in earlier diagnostics; any selection effect would favor the
predictors, so the transfer results below are, if anything, optimistic.

\Needspace{60pt}
\subsection{Do the Predicted Rankings Transfer?}
We fit one predictor per operation and compare its ordering with the
measured ranking. Table~\ref{a:tab:recovery} separates fit to
training states from transfer to other scenes. Spearman
$\rho=1$ means the same ordering; $\rho=0$ means no rank correlation.

\begin{table}[H]
\centering\small
\caption{\textbf{Predicted Rankings Transfer Weakly across Scenes.}
Mean within-block Spearman correlation (higher is better).}
\label{a:tab:recovery}
\renewcommand{\arraystretch}{1.25}
\setlength{\tabcolsep}{4pt}
\begin{tabular}{@{}p{\dimexpr\linewidth-117pt\relax}>{\raggedleft\arraybackslash}p{31pt}>{\raggedleft\arraybackslash}p{31pt}>{\raggedleft\arraybackslash}p{31pt}@{}}
\toprule
Evaluation & \DQRBadge{D} & \DQRBadge{Q} & \DQRBadge{R}\\
\midrule
Fitting states & 0.225 & 0.113 & 0.191\\
\midrule
Nested held-out scenes & 0.071 & $-0.092$ & $-0.093$\\
Reused evaluation states & 0.029 & 0.109 & 0.051\\
\bottomrule
\end{tabular}
\end{table}

Correlations are weak even on fitting states (0.113--0.225).
On held-out scenes, \DQRBadge{D} falls to 0.071 and
\DQRBadge{Q}/\DQRBadge{R} become weakly negative.
The reused evaluation states are also near zero. These scores do not
reliably recover the measured rankings.

\Needspace{240pt}
\subsection{Do Predicted Rankings Improve Allocation?}
We next replace \DQRDirect{}'s measured rankings with either three
separate predictions or one shared prediction. All rules use the same
eight evaluation states, operation counts, selection order, and B1/B2
byte budgets. Table~\ref{a:tab:recovery-replay} measures the resulting
reference-action NLL.

\begin{table}[H]
\centering\small
\caption{\textbf{Measured Rankings Give Better Allocations.}
Reference-action NLL ($\times10^{-3}$) on eight states (lower is better).}
\label{a:tab:recovery-replay}
\renewcommand{\arraystretch}{1.25}
\setlength{\tabcolsep}{5pt}
\begin{tabular}{p{\dimexpr\linewidth-130pt\relax}>{\raggedleft\arraybackslash}p{50pt}>{\raggedleft\arraybackslash}p{50pt}}
\toprule
Ranking rule & B1 & B2\\
\midrule
Predicted separate & 40.22 & 40.08\\
Predicted unified & 49.16 & 49.59\\
\midrule
\rowcolor{TableOurs}
Measured \DQRBadge{D}\DQRBadge{Q}\DQRBadge{R} & \textbf{22.87} & \textbf{22.69}\\
\bottomrule
\end{tabular}
\end{table}

Measured \DQRTriplet{} has lower NLL on every evaluation state at both
budgets. Separate predictions still have about 76\% higher mean NLL than
measured \DQRTriplet{}. They improve over a unified prediction on average, but
one state contributes about 95\%/94\% of that gain at B1/B2.
The learned ranking rules preserve the complete reference action on all
eight states, so NLL reveals differences that an exact-action match
does not. Together, the two tests show that fitted combinations of
these 47 scores do not reach the headroom of measured allocation;
closing it calls for signals of an operation's actual effect. \Ours
obtains such a signal for precision online, through the exact
attention-output reconstruction loss of
Appendix~\ref{a:sec:closedloop-procedure}.

%% file: sec/E_local_analysis.tex
\section{Local Analysis of Operation-Specific Rankings}
\label{a:sec:local-analysis}
This appendix gives the derivations and examples used in
Section~\ref{m:sec:usage-sensitivity}, followed by a sufficient condition
under which one ranking can guide multiple operations.

\subsection{Deletion and Quantization Effects}
For one attention head, write $p_i=\softmax_i(q^\top k_i/\sqrt d)$
and $o=\sum_i p_i v_i$. Removing position $i$, while holding the
remaining logits and values fixed, renormalizes their weights by
$1/(1-p_i)$. Thus
\begin{equation}
 o_{-i}=\frac{o-p_i v_i}{1-p_i},\qquad
 o_{-i}-o=p_i\frac{o-v_i}{1-p_i},
\end{equation}
which proves Eq.~\eqref{m:eq:delete-local}. For a deleted group $S$, the same
identity holds with $p_i$ replaced by its attention mass $\alpha_S$ and
$v_i$ by its attention-weighted mean $\bar v_S$.

For quantization, let $u_i=q^\top\delta k_i/\sqrt d$ and interpolate
$p_i(t)=\softmax_i(z+tu)$ with
$o(t)=\sum_i p_i(t)(v_i+t\delta v_i)$. Differentiation at $t=0$ gives
\begin{align}
 p_i'(0)&=p_i\left(u_i-\sum_jp_ju_j\right),\\
 o'(0)&=\sum_i p_i\delta v_i+\sum_i p_i(v_i-o)u_i.
\end{align}
This is the first-order change in Eq.~\eqref{m:eq:per-use}. The value
error and key-induced attention change depend on the realized rounding
errors, which deletion does not involve.

\subsection{An Explicit Ranking Reversal}
\label{a:app:counter}
Use equal attention over $v_1=(1,1)$, $v_2=(1,1/4)$, and $v_3=(0,0)$,
with zero keys and query. Let the loss be squared distance from the
full-precision output $o^*=(2/3,5/12)$. Per-vector symmetric two-bit
round-to-nearest quantization maps $v_2$ to $(1,0)$ and leaves the
other values exact. Direct calculation gives
\begin{equation}
\begin{aligned}
 D_1&=65/576>D_2=5/144,\\
 Q_1&=R_1=0<Q_2=R_2=1/144.
\end{aligned}
\end{equation}
Position 1 is more important to retain, while position 2 benefits more
from high precision. The reversal occurs with the same attention and
loss, without query changes. The measurements in complete navigation
models show the same pattern at scale: \DQRBadge{D}/\DQRBadge{Q} and
\DQRBadge{D}/\DQRBadge{R} reversals occur in all 48 NaVILA states
(Appendix~\ref{a:sec:currentranks}).

\subsection{When a Shared Ranking Suffices}
\label{a:sec:single-ranking}
Write the per-attention perturbations as
$e_i^{\mathrm{del}}=(o-v_i)/(1-p_i)$ and
$e_i^{\mathrm q}=\delta v_i+u_i(v_i-o)$. Expanding the squared output
change gives diagonal terms $p_i^2\|e_i\|^2$ and cross-position terms.
When the cross terms average out, the local approximation becomes
\begin{equation}
 \E_q\|\delta o\|^2\approx\sum_i U_i\kappa_a(i),\quad
 U_i=\E_q[p_i^2],
 \label{m:eq:usage-sensitivity}
\end{equation}
where $\kappa_a(i)=\E_q[p_i^2\|e_i^a\|^2]/U_i$ is the sensitivity
for operation $a$. Independent zero-mean quantization errors are
one sufficient condition for vanishing cross terms. This separable
model omits interactions and shared metadata costs.

\begin{proposition}[A sufficient condition for one ranking]
\label{m:prop:single-ranking}
Let operation $a$ have cost $c_a\ge0$ and separable damage
$U_i\kappa_a(i)$ at position $i$. If
$\kappa_a(i)=\alpha_a g(i)$ with $\alpha_a,g(i)\ge0$, then for every
$\lambda>0$ the minimizers of
$\sum_i U_i\kappa_{a_i}(i)+\lambda\sum_i c_{a_i}$ assign bytes in
bands of $x_i=U_i g(i)$: a strictly larger $x_i$ never receives fewer
bytes. Ties in $x_i$ can be ordered by cost.
\end{proposition}

\begin{proof}
Each position independently minimizes $h_a(x)=\alpha_a x+\lambda c_a$.
For $x<x'$ with minimizing operations $a,a'$, optimality gives
$h_a(x)\le h_{a'}(x)$ and $h_{a'}(x')\le h_a(x')$. Adding yields
$(\alpha_a-\alpha_{a'})(x-x')\le0$, hence
$\alpha_a\ge\alpha_{a'}$. The first inequality then gives
$\lambda(c_{a'}-c_a)\ge(\alpha_a-\alpha_{a'})x\ge0$, so~${c_{a'}\ge c_a}$.
\end{proof}

Without proportional sensitivities, the preferred ordering can change
with the budget. Consider deletion, low precision, and full precision
with costs $0,c,2c$, respectively. Full precision has zero damage;
the deletion/low-precision damages are $10/1$ at position A and $8/6$
at position B. With budget $c$, storing A at low precision and deleting
B is optimal (damage 9), giving A more bytes. With budget $3c$,
storing A at low precision and B at full precision is optimal (damage
1), giving B more bytes. One fixed ranking cannot generate both
allocations by assigning more bytes to the higher-ranked position.
The condition and example explain why a shared ranking can fail, and
they match Appendix~\ref{a:sec:native-sameinfo}: one shared measured
ranking reaches most of the oracle's gain, and operation-specific
rankings supply the rest in every setting.